\documentclass[11pt,a4paper,twocolumn]{article}
\usepackage[T1]{fontenc}
\usepackage{lmodern,microtype}
\usepackage[inner=17mm,outer=17mm,top=19mm,bottom=21mm]{geometry}
\usepackage{amsmath,amssymb,array,booktabs,graphicx,xcolor}
\usepackage[colorlinks=true,linkcolor=linkink,citecolor=linkink,urlcolor=linkink]{hyperref}
\definecolor{linkink}{HTML}{28435C}
\makeatletter
\newcommand{\preprintopening}[1]{%
  \twocolumn[{%
    \centering
    {\fontsize{23}{26}\selectfont\bfseries\@title\par}
    \vspace{10pt}{\large \@author\par}
    \vspace{14pt}
    \begin{minipage}{.84\textwidth}
      \small
      {\bfseries Abstract}\par\smallskip
      #1
    \end{minipage}\par
    \vspace{7mm}
  }]%
}

\long\def\@makecaption#1#2{%
  \vskip\abovecaptionskip
  \begingroup\small
  \sbox\@tempboxa{\textbf{#1.}\enspace #2}%
  \ifdim\wd\@tempboxa>\hsize
    \noindent\textbf{#1.}\enspace #2\par
  \else
    \hb@xt@\hsize{\hfil\box\@tempboxa\hfil}%
  \fi
  \endgroup
  \vskip\belowcaptionskip
}
\makeatother

\newcommand{\SE}{\mathrm{SE}(3)}
\newcommand{\clip}{\operatorname{clip}}
\newcommand{\one}{\mathbb{1}}
\hypersetup{pdftitle={TSDF Surface Verification in Stereo SLAM},pdfsubject={First-surface accuracy and coverage in passive stereo mapping}}

\title{TSDF Surface Verification in Stereo SLAM}
\author{Artemii Mavlitov\qquad Sviatoslav Gladyshev}
\hypersetup{pdfauthor={Artemii Mavlitov, Sviatoslav Gladyshev}}

\newcommand{\LaserRayCount}{4,974,376}

\newcommand{\VOneSGM}{13.36\%}
\newcommand{\VOneLearned}{12.34\%}
\newcommand{\VTwoSGM}{14.94\%}
\newcommand{\VTwoLearned}{19.29\%}

\newcommand{\CorrectedVOneDelta}{-0.04}
\newcommand{\CorrectedVTwoDelta}{+15.49}
\newcommand{\ArchivedVOneDelta}{-0.05}

\begin{document}
\preprintopening{
We measure how visibility filtering affects the first depth returned by a passive-stereo map. Five TSDF fusion variants receive the same stereo measurements, camera poses and query rays. The evaluation uses corrected crossing normals and conservative bounds for projecting surface disks. On three analytic scenes, full crossing verification raises the fraction of depths within 5~cm of the reference by 8.81--13.11 percentage points over uniform fusion. A support-aware free-space gate accounts for most of the increase. With registered poses on two ETH3D sites, this gate raises the same score from 9.80\% to 29.16\% and from 3.47\% to 13.56\%. Requiring additional surface support reduces premature hits on both sites at a small cost in accuracy and coverage. With stereo-estimated poses on two EuRoC clips, verified maps reach 13.77\% and 16.82\% within 5~cm of Leica scan depth, with corresponding coverage of 98.37\% and 94.90\%. A matched comparison with pretrained S$^2$M$^2$ and HITNet shows that verification can improve neural stereo maps and that the magnitude and coverage cost vary by scene and frontend.
}

\section{Introduction}
An early intersection in a reconstructed map can make observed free space appear occupied. Removing unsupported intersections can also leave rays without depth. We evaluate these two errors jointly for a passive-stereo TSDF, using independent query views to measure coverage, accuracy at 5~cm and the frequency of premature hits. Stereo supplies both metric landmarks and dense depth. Supplying the same trajectory to each fusion variant isolates the mapping decision, while estimated-pose runs expose the errors that remain when the trajectory comes from image tracking.

\subsection{Main contributions}
We derive and test a corrected normal stencil for partially observed TSDF neighborhoods and a conservative projection bound for disk intersections. We then compare five fusion variants under common inputs, including against independent Faro scans at two ETH3D sites. A second comparison varies the stereo frontend and crossing verification while holding tracking and assessment fixed across five cases. The analysis separates depth coverage from first-hit accuracy and repeats the pose-source comparison under a shared mapper. Controlled depth and pose perturbations show where crossing verification loses accuracy.

\begin{figure*}[t]
\centering
\includegraphics[width=\linewidth]{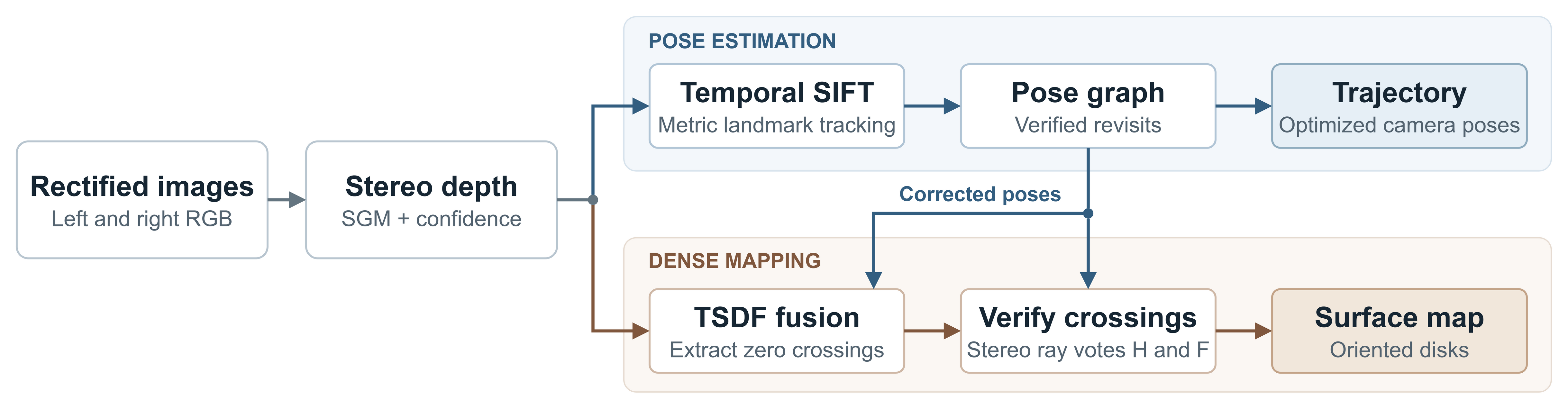}
\caption{Estimated-pose reconstruction. Stereo depths initialize landmarks and supply observations for TSDF fusion. Corrected poses place observations in the map and project crossings into the input views for the visibility test.}
\label{fig:pipeline}
\end{figure*}

\section{Related work}
\paragraph{Sparse stereo localization.}
ORB-SLAM3 uses sparse landmarks, place recognition, bundle adjustment, and map merging in visual and visual--inertial modes~\cite{orb}. Its sparse output can be coupled to a dense mapper. The tracker used in our main experiments matches temporal SIFT descriptors, estimates metric motion from stereo landmarks, and verifies graph constraints from revisits.

\paragraph{Dense maps and stereo Gaussians.}
Volumetric fusion accumulates truncated signed distances and extracts an isosurface~\cite{curless}. 3D Gaussian Splatting represents appearance with anisotropic kernels~\cite{gs}. 2D Gaussian Splatting uses planar primitives to improve consistency of the visible surface~\cite{twodgs}. Photo-SLAM couples ORB-SLAM3 with Gaussian appearance mapping and evaluates stereo on EuRoC~\cite{photo}. Stereo-GS combines stereo DROID-SLAM, FoundationStereo, multi-view depth filtering, and Gaussian mapping~\cite{stereogs}. StereoGS-SLAM adapts the Gaussian scale to stereo depth and also optimizes semantic features~\cite{semantic}. AERGS-SLAM adds learned illumination-robust features and an exposure model~\cite{aergs}. GeoGS-SLAM investigates geometry-only monocular Gaussian mapping and correction after loop closure~\cite{geogs}. Our implementation uses multi-view checks at the \emph{zero-crossing} stage of surface fusion and explicitly measures false hits in front of the observed surface. Its Gaussian export is derived analytically from the geometric map.

Free-space evidence is already used in volumetric reconstruction~\cite{curless}. Merrell et al.\ combine support, free-space violations and occlusions when fusing stereo depth maps~\cite{merrell}. Sch\"onberger et al.\ use cross-view geometric consistency to filter depth and normals~\cite{pixelmvs}. Here the votes act on extracted TSDF crossings. We measure their effect against uniform fusion and a Merrell-style prefilter implemented within the same pipeline.

\paragraph{Underwater mapping.}
SurfSLAM uses learned underwater disparity and combines stereo with inertial, pressure, and Doppler velocity measurements~\cite{surfslam}. It introduces a useful shipwreck benchmark. Our underwater evaluations use the Wildflow reef model~\cite{wildflow} and a selected real stereo clip from AFRL~\cite{afrl}. The comparison to SurfSLAM addresses sensor assumptions and mapping objectives. Published measurements for other methods retain their original datasets and protocols.

\section{Method}
Figure~\ref{fig:pipeline} shows the estimated-pose pipeline. The controlled fusion comparisons supply the trajectory directly.

\subsection{Metric stereo}
Let $T_i=(R_i,t_i)\in\SE$ map the left rectified camera at frame $i$ to the world. For focal length $f$, principal point $(c_x,c_y)$, known baseline $B$, and rectified disparity $d=u_L-u_R$, we form
\begin{equation}
 \begin{aligned}
 z&=\frac{fB}{d}, \qquad \mathbf x=zK^{-1}[u_L,v_L,1]^\top,\\
 \sigma_z^2&\simeq\left(\frac{z^2}{fB}\right)^2\!\sigma_d^2+\sigma_0^2 .
 \end{aligned}
 \label{eq:stereo}
\end{equation}
The first-order variance models independent disparity and additive depth noise at fixed calibration. Baseline or focal-length error produces first-order systematic scale error. The standard matcher applies StereoSGBM~\cite{sgm} after contrast normalization. Its confidence uses left--right disparity residual, local contrast, photometric agreement, and range gates. With left--right discrepancy $r$ in pixels, the code uses the heuristic scale $\operatorname{clip}(0.005+(0.53+0.44r)z^2/(fB),0.009,0.20)$~m. The analytic variance above explains the depth dependence. Tabuhan and AFRL replay separate native-pixel stereo pipelines with their own noise proxies. These scales have no empirical interval calibration.

\subsection{Temporal SIFT tracker}
The estimated-pose tables use a temporal SIFT tracker. A SIFT keypoint is assigned a 3D coordinate in its own left camera using Eq.~\eqref{eq:stereo} when its stereo confidence is at least 0.59. Between two frames, we keep mutual descriptor matches that pass a 0.80 ratio test in both directions. For reference frame $j$ and current frame $i$, EPNP with RANSAC estimates the relative transform $Z_{i\leftarrow j}=(R_{i\leftarrow j},t_{i\leftarrow j})$ from 3D points $X_{jk}$ to 2D keypoints $y_{ik}$. The inlier tolerance is 2.1~px. When both frames have depth at a match, we test
\begin{equation}
 \begin{aligned}
 \widehat z_{ik}&=e_3^\top(R_{i\leftarrow j}X_{jk}+t_{i\leftarrow j}),\\
 \left|\widehat z_{ik}-z_{ik}\right|
 &< 0.03\,\mathrm m+2.65\sqrt{\sigma_{jk}^2+\sigma_{ik}^2}.
 \end{aligned}
 \label{eq:temporal-depth}
\end{equation}
The retained inliers refine the left reprojection error with Levenberg--Marquardt. The tracker also checks feature spread, reprojection error, positive depths, and plausible motion. It keeps the last 12 localized frames and tests every second entry from newest to oldest within a 20-index gap. For the first accepted matching reference, $T_i=T_j Z_{i\leftarrow j}^{-1}$. A failure leaves that frame outside the estimated trajectory.

\subsection{Verified revisits and metric graph correction}
Keyframes are selected at least eight stereo indices apart, with the final input added if it localizes. Candidate revisits must be at least 36 frames and 1.45~m of traveled path apart. The estimated viewpoints must be within 0.75~m and have compatible directions. At most four candidates are checked per keyframe. Mutual SIFT matches give metric PnP constraints that must pass inlier count, feature spread, stereo-depth agreement, and pose-change tests. The archive serves nearby revisits within the current metric estimate. Its recall can decrease under large accumulated drift.

For an edge $Z_{ij}=(R_{ij},t_{ij})$ and $T_i^{-1}T_j=(\widetilde R_{ij},\widetilde t_{ij})$, we optimize
\begin{align}
 r_{ij} &=\begin{bmatrix}
  \operatorname{Log}_{\mathrm{SO}(3)}(R_{ij}^{\top}\widetilde R_{ij})^\vee/\sigma_R\\
  R_{ij}^{\top}(\widetilde t_{ij}-t_{ij})/\sigma_t
 \end{bmatrix},\notag\\
 \{T_i^*\} &= \arg\min_{T_0=T_0^{\mathrm{initial}}}\sum_{(i,j),k} 2\big(\sqrt{1+(r_{ij,k}/1.5)^2}-1\big).
 \label{eq:graph}
\end{align}
Adjacent odometry edges originate from the visual solution, with fixed scales of 0.013~m and 0.009~rad. Loop edges originate from the verified metric correspondences. The first pose fixes the gauge. The sparse least-squares solver is limited to 32 function evaluations. The implementation interpolates $T_i^*T_i^{-1}$ between optimized keyframes and fuses observations again using the corrected poses. Graph ATE is computed from the corrected final estimate. A checkpoint uses only edges already available at its time index.

\subsection{TSDF fusion and visibility votes}
We sample stereo endpoints on a staggered pixel lattice and integrate a narrow band around each endpoint. For camera origin $t_i$ and world forward axis $a_i=R_i[0,0,1]^\top$, the projective TSDF contribution at voxel center $q$ is
\begin{equation}
 \begin{aligned}
 F_{ip}(q)&=\clip\big(z_{ip}-a_i^\top(q-t_i),-\mu,\mu\big),\\
 F(q)&=\frac{\sum_{i,p} w_{ip}(q)F_{ip}(q)}{\sum_{i,p} w_{ip}(q)}.
 \end{aligned}
 \label{eq:tsdf}
\end{equation}
Here $p$ indexes a sampled pixel and $w_{ip}(q)$ counts the seven offsets that round down into the voxel of center $q$. The offsets are spaced by 0.83 voxels along the ray scaled to unit axial depth. The default grid spacing is 3.5~cm and $\mu=2.49$ voxels. Neighboring observed voxels with differing nonnegative status define crossings by linear interpolation. Each crossing is stored as a finite disk. The isosurface extraction and disk projection below define the evaluated kernel.

For each crossing $q$ and view $i$ that sees its projection, let $z_q$ be the projected axial depth, and $D_i$, $c_i$ and $\sigma_i$ the measured depth, confidence and noise scale at that pixel. In the $3\times3$ neighborhood, $n_i$ is the number of valid pixels, $L_i$ the lowest reliable depth and $S_i$ the largest noise scale. The hit and free-space margins are
\[
 \begin{aligned}
 \delta_i &= .019+\clip(.68\sigma_i,.011,.056),\\
 \eta_i &= .025+\clip(.77S_i,.014,.080).
 \end{aligned}
\]
The votes are
\begin{equation}
 \begin{aligned}
 H(q)&=\sum_i \one[c_i\ge .66,\ |D_i-z_q|\le\delta_i],\\
 F_{\mathrm{free}}(q)&=\sum_i\one[n_i\ge6,\ L_i-z_q>\eta_i].
 \end{aligned}
 \label{eq:votes}
\end{equation}
All lengths in the tests are in meters. The neighborhood minimum avoids treating a foreground edge as free space. A farther crossing can be occluded, so a shallower reference measurement does not contribute a contradiction. A crossing is retained if
\begin{equation}
 \begin{gathered}
 \big[H\ge2\ \lor\ (H=1 \land F_{\mathrm{free}}=0)\big]\\
 {}\land\big[F_{\mathrm{free}}\le1\ \lor\ 2F_{\mathrm{free}}\le H\big].
 \end{gathered}
 \label{eq:retain}
\end{equation}
This rule discards unsupported crossings and repeated violations of observed free space. It uses nearest-pixel projection inside the image with a two-pixel margin and crossing depth at least 0.40~m. Surface colors and noise scales use means weighted by squared confidence and a Gaussian of the normalized hit residual. Votes reuse fusion views and can be correlated across pairs. Held-out depth enters evaluation only.

\subsection{Zero-crossing geometry}
For a sign-changing edge from voxel center $q_0$ to $q_1=q_0+v e_j$, with voxel spacing $v$ and field values $F_0,F_1$, place the crossing at $q=q_0+\alpha v e_j$, where $\alpha=F_0/(F_0-F_1)$. At each endpoint $q_a$, let $s_-,s_+\in\{0,1\}$ indicate observed neighbors in direction $e_k$. When at least one is observed, the derivative is
\begin{equation}
 D_k F(q_a)=
 \frac{F(q_a+s_+v e_k)-F(q_a-s_-v e_k)}{v(s_++s_-)} .
 \label{eq:derivative}
\end{equation}
This gives the centered $2v$ span when both neighbors are observed and a $v$ span for one-sided differences. Interpolate the derivatives with weights $1-\alpha,\alpha$ when both endpoints provide estimates, use the available endpoint when only one provides an estimate, and set the component to zero when neither does. On axis $j$, substitute the edge chord $(F_1-F_0)/v$ if the derivative is zero or has an inconsistent sign. Normalize the resulting vector to obtain the disk normal. Slab integration keeps the halo samples needed by both endpoints. Disk radius is $0.91v$ in the TSDF extraction.

\subsection{Disk projection and ray queries}
For a disk of radius $r$ centered at $(x,y,z)$ in a query camera with focal length $f$, the search window extends by the bounds below when $z>r$.
\begin{equation}
 b_x=\frac{fr\sqrt{1+(x/z)^2}}{z-r},\qquad
 b_y=\frac{fr\sqrt{1+(y/z)^2}}{z-r}.
 \label{eq:disk-bounds}
\end{equation}
Indeed, any disk offset $\Delta$ satisfies $\|\Delta\|\le r$. By Cauchy--Schwarz, the numerator in $\Delta u=f(\Delta x-(x/z)\Delta z)/(z+\Delta z)$ has magnitude bounded by $fr\sqrt{1+(x/z)^2}$, and the denominator is at least $z-r>0$. When the bounding sphere reaches or passes the camera plane, the rasterizer examines the full image for any disk surviving the axial range check.

For a query ray $t+\lambda d$ with unit axial component in camera coordinates, disk center $p$ and unit normal $n$, the candidate depth is $\lambda=n^\top(p-t)/(n^\top d)$. The rasterizer omits $|n^\top d|\le10^{-12}$ and accepts intersections inside the disk at axial depths in $(0.20,12]$~m. Each pixel stores the nearest accepted hit. The analytic fixtures cover oblique planes, a sphere, and slab seams. An exhaustive per-ray calculation checks peripheral, grazing, overlapping, and clipping-plane disks. The Gaussian PLY export uses the disk centers and normals with a tangential scale of $r/2.35$ and a thinner normal scale. All depth metrics in the corrected comparison use disk intersections.

\subsection{Fusion variants}
Uniform TSDF supplies the common crossings for the three post-fusion variants below. In this comparison, write $F_c=F_{\mathrm{free}}$.
\begin{itemize}
\item \textbf{Support-only TSDF} requires $H\ge1$.
\item \textbf{Support-aware free-space gate} requires $(F_c=0\lor H\ge2)\land(F_c\le1\lor2F_c\le H)$. It accepts uncontested crossings. Support enters the decision when there is a contradiction.
\item \textbf{Verified TSDF} applies both gates, giving Eq.~\eqref{eq:retain}.
\end{itemize}

The fifth variant is a \textbf{Merrell-style visibility prefilter}, a within-pipeline adaptation of the confidence-based rule in Merrell et al.~\cite[Sec.~4.2]{merrell}. It projects each reference view's two preceding and two following sampled depth maps into the reference image, with the closest hypothesis per pixel retained separately for each source map. It picks the highest-confidence hypothesis, combines candidates within 3.5~cm, and requires at least two supporting views. Confidence penalties for reference-view occlusions and source-view free-space violations reduce the score. Observations with positive scores feed the shared TSDF. The prefilter uses this benchmark's stereo confidence and downstream map renderer. The published median hole filling and triangulated surface construction lie outside the adaptation. The comparison measures the effect of the adapted prefilter inside the shared pipeline.

\section{Evaluation protocol}
\label{sec:protocol}

\subsection{Controlled fusion comparison}
All five variants in a scene use the same SGM stereo measurements, input sampling, reference camera poses, voxel spacing of 3.5~cm, query cameras, and reference masks. The prefilter can change the depth estimates and which pixels enter TSDF integration. The three post-fusion variants share the uniform TSDF's zero crossings. Fusion candidates use every third eligible input frame and include the last available frame. Selected thresholds, scene identities, seeds, and hashes of the core experiment files were recorded before scoring in the frozen protocol. We evaluate three new analytic scenes (Loading Bay, Close Shelves, and Outdoor Bins) with 73 stereo pairs and 12 displaced query cameras each. Camera resolution is $640\times448$, with $f=435$~px and a 0.16~m baseline. Query resolution is $480\times336$.

Delivery Area and Electro are physical sites from ETH3D~\cite{eth3d}. Each clip starts with the first 80 synchronized wide-stereo pairs with registered camera poses. Pairs at indices $5,15,\dots,75$ are held out from both inputs. The varying initial calibrations are rectified into a shared grid per clip. Independently acquired Faro scans are projected into the held-out left cameras with the registered benchmark poses. The reference mask selects scan-supported neighborhoods with local depth consistency. The geometric measurements and image poses share the benchmark's registration. These tests measure reconstruction with supplied poses. Four earlier clips and two later EuRoC segments from the same instrumented rooms complete the comparison. The later V1 and V2 segments use disjoint input intervals relative to the earlier clips.

\subsection{First-surface and pose metrics}
For eligible reference rays $\Omega$, $v_i$ indicates a finite predicted first hit, and $z_i^\mathrm{ref}$ is valid reference depth. We report
\begin{equation}
 \begin{aligned}
 C&=\frac{1}{|\Omega|}\sum_{i\in\Omega}v_i,\\
 A_\tau&=\frac{1}{|\Omega|}\sum_{i\in\Omega}v_i\one\big(|\widehat z_i-z_i^\mathrm{ref}|\le\tau\big),\\
 P_{10}&=\frac{1}{|\Omega|}\sum_{i\in\Omega}v_i\one\big(\widehat z_i<z_i^\mathrm{ref}-0.10\,\mathrm m\big).
 \end{aligned}
 \label{eq:metrics}
\end{equation}
The primary endpoint $A_5$ uses $\tau=0.05$~m. Coverage $C$ includes every finite hit, and missing predictions contribute zero to all three numerators. A decrease in $P_{10}$ can therefore come with a loss of coverage. Reference depths are in $[0.55,7.8]$~m. The edge subset dilates by one pixel around reference depth jumps exceeding 12~cm. Depth MAE is conditional on valid predictions. The artifact gives per-view counts and range and edge strata.

For estimated-pose maps, we score the corrected kernels with the same pose estimates on the original EuRoC V1 and V2 clips. The early reference comparisons and alignment conventions are documented in Appendix~\ref{app:archived}. In the repeatability study, three pose sources (Temporal SIFT, stereo ORB-SLAM2, and stereo RTAB-Map) each have five executions per clip on Factory, Leica V1, and Leica V2. Each group uses three fresh runs and two compatible archived trajectories, for 27 fresh and 18 archived executions. A run below 80\% required pose coverage counts as a localization failure. Translation ATE is a rigid-aligned RMSE over available matched poses. All three trackers use the same corrected mapping procedure and candidate fusion indices when estimating mapping quality, with learned S$^2$M$^2$ depths on Factory and SGM depths on Leica clips. The mapper uses only candidates with available poses. ATE and depth scores should be interpreted with the corresponding coverage and failure counts.

\subsection{Sensitivity and statistical scope}
The synthetic depth stress tests add noise with axial standard deviation $s_2(z/2\,\mathrm m)^2$, with $s_2\in\{0,1.5,4\}$~cm. A separate stress test perturbs the input camera poses with independent zero-mean translation and rotation errors with per-component scales $(0,0)$, $(2\,\mathrm{cm},0.5^\circ)$ and $(6\,\mathrm{cm},1.5^\circ)$. Query poses remain fixed. This design probes local measurement sensitivity.

We summarize fixed-clip execution variability by the median, range, interquartile range, and bootstrap interval. Paired mapping intervals resample blocks of four ordered query views with 2,500 draws. These are within-clip intervals. The effective number of physical sites for the independent ETH3D comparison is two.

\section{Results}
\label{sec:geometry-v2}

\subsection{Five fusion variants with common inputs}
Table~\ref{tab:geometry-v2-fusion} shows all three first-surface metrics for every scene. An analytic fixture gives zero angular error on the inclined affine field evaluated by the original audit; the original stencil gave $15.79^\circ$. The peripheral disk gives 1,100 rasterized hits, matching the 1,100 exact ray intersections. Appendix~\ref{app:kernel-history} records the geometry correction on the historical inputs.

\begin{table*}[t]
\centering\fontsize{9.5}{11}\selectfont\setlength{\tabcolsep}{2.45pt}
\caption{Fusion ablation with reference poses. Entries are percentages on common reference rays. U, M, S, F and V denote uniform TSDF, the Merrell-style prefilter, support only, the support-aware free-space gate, and verified TSDF. Bold marks the best score within each scene and metric.}
\label{tab:geometry-v2-fusion}
\begin{tabular}{@{}l*{5}{r}@{\hspace{6pt}}*{5}{r}@{\hspace{6pt}}*{5}{r}@{}}
\toprule
& \multicolumn{5}{c}{Accuracy $A_5 \uparrow$} & \multicolumn{5}{c}{Coverage $C \uparrow$} & \multicolumn{5}{c}{Premature hits $P_{10}\downarrow$} \\
\cmidrule(lr){2-6}\cmidrule(lr){7-11}\cmidrule(l){12-16}
Scene & U & M & S & F & V & U & M & S & F & V & U & M & S & F & V \\
\midrule
\multicolumn{16}{@{}l}{\textit{New analytic scenes}} \\
Loading bay & 64.12 & 69.78 & 64.82 & 72.89 & \textbf{72.93} & \textbf{99.62} & 97.78 & 99.47 & 99.38 & 99.29 & 27.05 & 19.50 & 25.94 & 12.39 & \textbf{12.20} \\
Close shelves & 71.09 & 75.50 & 79.12 & 81.83 & \textbf{82.76} & \textbf{99.18} & 97.59 & 98.55 & 98.76 & 98.17 & 23.18 & 15.48 & 13.25 & 10.19 & \textbf{8.50} \\
Outdoor bins & 69.38 & 73.22 & 70.73 & 82.36 & \textbf{82.49} & \textbf{99.82} & 98.72 & 99.77 & 99.75 & 99.71 & 24.09 & 17.28 & 22.44 & 5.70 & \textbf{5.47} \\
\addlinespace[2pt]
\multicolumn{16}{@{}l}{\textit{Independent ETH3D sites}} \\
Delivery Area & 9.80 & 19.52 & 11.96 & \textbf{29.16} & 29.06 & \textbf{99.61} & 82.86 & 99.02 & 99.29 & 97.83 & 85.95 & 43.47 & 81.51 & 20.76 & \textbf{19.15} \\
Electro & 3.47 & 9.45 & 4.43 & \textbf{13.56} & 13.43 & \textbf{99.90} & 92.89 & 99.67 & 99.62 & 98.30 & 92.39 & 67.77 & 89.41 & 35.03 & \textbf{33.67} \\
\addlinespace[2pt]
\multicolumn{16}{@{}l}{\textit{Other comparison clips}} \\
Leica V1 later & 8.89 & \textbf{10.39} & 9.32 & 9.78 & 9.82 & \textbf{99.29} & 95.72 & 98.72 & 98.16 & 97.30 & 46.81 & 37.77 & 43.36 & 35.83 & \textbf{34.90} \\
Leica V2 later & 2.77 & 7.50 & 5.28 & 12.51 & \textbf{12.56} & \textbf{97.95} & 75.91 & 94.36 & 93.62 & 88.29 & 91.03 & 55.79 & 81.25 & 52.91 & \textbf{46.83} \\
House & 57.65 & 63.70 & 64.23 & \textbf{70.15} & 69.22 & \textbf{98.49} & 87.68 & 96.37 & 97.53 & 94.78 & 31.35 & 11.05 & 20.98 & 12.12 & \textbf{10.38} \\
Factory & 26.55 & 36.42 & 27.11 & \textbf{41.75} & 41.58 & \textbf{93.05} & 74.97 & 92.20 & 91.59 & 90.72 & 50.44 & \textbf{19.43} & 48.69 & 22.11 & 21.66 \\
Leica V1 & 16.90 & 17.38 & \textbf{17.53} & 16.11 & 16.10 & \textbf{99.87} & 97.79 & 99.78 & 97.88 & 97.39 & 56.68 & 51.48 & 55.05 & 36.35 & \textbf{36.11} \\
Leica V2 & 1.46 & 9.14 & 2.85 & 26.61 & \textbf{26.64} & \textbf{99.58} & 83.61 & 98.49 & 97.48 & 95.12 & 96.76 & 64.60 & 92.69 & 37.43 & \textbf{35.06} \\
\addlinespace[2pt]
\bottomrule
\end{tabular}

\end{table*}

Full verification improves $A_5$ over uniform TSDF by 8.81, 11.67 and
13.11 percentage points on Loading Bay, Close Shelves and Outdoor Bins.
Adding the support requirement to the free-space gate contributes only
0.04, 0.94 and 0.13 points, respectively. On the later V1 clip, the
Merrell-style prefilter leads at 10.39\% $A_5$, with verified TSDF at
9.82\%. On the later V2 clip, verified TSDF leads at 12.56\% $A_5$
and covers 88.29\% of reference rays.

\begin{figure*}[t]
\centering
\includegraphics[width=\linewidth]{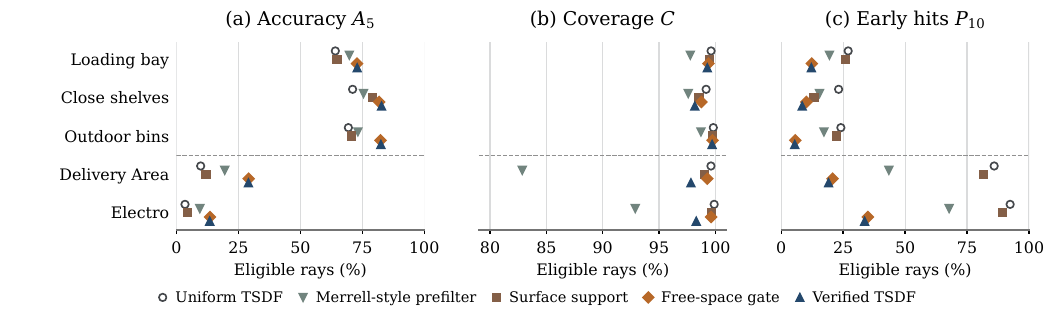}
\caption{Trade-off between accuracy, coverage and premature hits on the five new scenes. Methods share the same stereo input, poses and query rays within each scene.}
\label{fig:geometry-v2-fusion}
\end{figure*}

With registered poses on ETH3D Delivery Area and Electro, the free-space
gate yields 29.16\% and 13.56\% $A_5$, up from 9.80\% and 3.47\% with
uniform fusion. Adding the support gate changes $A_5$ by $-0.10$ and
$-0.13$ percentage points, with paired within-clip intervals of
$[-0.16,-0.04]$ and $[-0.16,-0.11]$ points. Verified depth covers 97.83\%
and 98.30\% of eligible rays. Figure~\ref{fig:geometry-v2-fusion} shows how
these accuracy and coverage scores relate to early hits.

\subsection{Sensitivity to depth and pose errors}
On Loading Bay, verified $A_5$ drops from 72.93\% to 47.86\% when depth
noise has a 4~cm standard deviation at 2~m. With the larger pose
perturbation (6~cm and $1.5^\circ$ standard deviations per component),
verified TSDF reaches 30.48\% and uniform TSDF reaches 31.71\%.

\begin{figure*}[t]
\centering
\includegraphics[width=\linewidth]{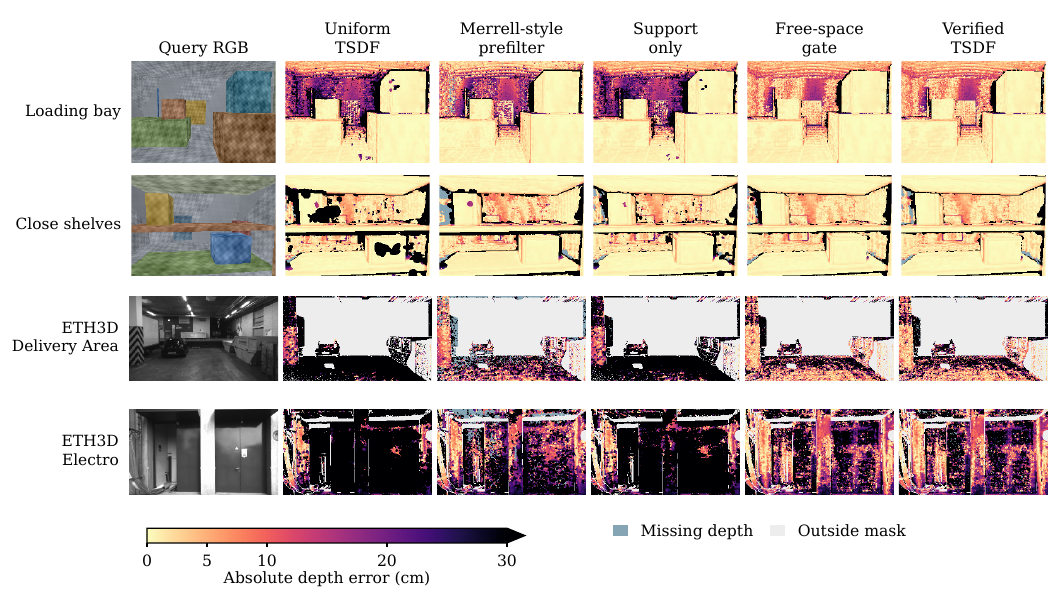}
\caption{First-surface depth error in held-out views. The error scale is clipped at 30~cm. Missing depth on an eligible ray and rays outside the reference mask have separate colors.}
\label{fig:geometry-v2-examples}
\end{figure*}

\subsection{Estimated poses and repeatability}
Table~\ref{tab:geometry-v2-estimated} compares uniform and verified TSDF with the corrected geometry and the same Temporal SIFT poses. On V1, the $A_5$ change is $\CorrectedVOneDelta$ percentage points, calculated from unrounded results. The archived renderer gave $\ArchivedVOneDelta$ percentage points on the same data and poses (Appendix~\ref{app:kernel-history}). V2 shows a larger increase, $\CorrectedVTwoDelta$ percentage points. Both clips have fewer premature hits after verification.

\begin{table}[t]
\centering\small
\caption{Corrected first-surface scores with estimated Temporal SIFT poses on the original Leica clips. All metric values are percentages.}
\label{tab:geometry-v2-estimated}
\begin{tabular}{@{}llrrr@{}}
\toprule
Clip & Variant & $A_5$ & $C$ & $P_{10}$ \\
\midrule
Leica V1 & Uniform & 13.81 & 99.24 & 40.77 \\
Leica V1 & Verified & 13.77 & 98.37 & 27.74 \\
Leica V2 & Uniform & 1.33 & 99.35 & 95.79 \\
Leica V2 & Verified & 16.82 & 94.90 & 38.62 \\
\bottomrule
\end{tabular}

\end{table}

Temporal SIFT and RTAB-Map pass the pose-coverage criterion in all runs (Table~\ref{tab:geometry-v2-repeats}). ORB-SLAM2 falls below it in all Factory runs and in three V2 runs. On V1, all three trackers have complete median pose coverage and median $A_5$ between 13.15\% and 13.77\%. The artifact reports each run and the spread within each group.

\begin{table*}[t]
\centering\small\setlength{\tabcolsep}{4pt}
\caption{Repeatability on fixed clips. Tracked and $A_5$ are median percentages, and ATE is the median translation RMSE. The interval describes the median $A_5$ obtained by resampling the five runs of that group.}
\label{tab:geometry-v2-repeats}
\begin{tabular}{@{}llrrrrr@{}}
\toprule
Scene & Pose source & Failures & Tracked & ATE (cm) & $A_5$ & $95\%$ interval \\
\midrule
Factory & ORB-SLAM2 & 5/5 & 32.8 & 126.52 & 16.55 & [8.51, 44.04] \\
Factory & RTAB-Map & 0/5 & 99.4 & 70.19 & 10.80 & [8.45, 16.07] \\
Factory & Temporal SIFT & 0/5 & 100.0 & 5.61 & 47.30 & [47.30, 47.30] \\
Leica V1 & ORB-SLAM2 & 0/5 & 100.0 & 2.43 & 13.68 & [13.58, 13.82] \\
Leica V1 & RTAB-Map & 0/5 & 100.0 & 2.31 & 13.15 & [12.78, 13.42] \\
Leica V1 & Temporal SIFT & 0/5 & 100.0 & 2.03 & 13.77 & [13.77, 13.77] \\
Leica V2 & ORB-SLAM2 & 3/5 & 75.7 & 10.82 & 15.45 & [13.08, 17.39] \\
Leica V2 & RTAB-Map & 0/5 & 100.0 & 6.76 & 14.17 & [12.28, 16.43] \\
Leica V2 & Temporal SIFT & 0/5 & 100.0 & 5.13 & 16.82 & [16.82, 16.82] \\
\bottomrule
\end{tabular}

\end{table*}

\section{Stereo frontend transfer}
\label{sec:learned-frontends}

We crossed two pretrained stereo models, S$^2$M$^2$~\cite{s2m2} and HITNet~\cite{hitnet}, with Uniform TSDF, the Free-space gate, and Verified TSDF. SGM supplies Uniform and Verified controls. Within each case, all eight configurations share the poses, input and query frames, eligibility masks, corrected surface kernels, and 3.5~cm voxel spacing. Factory uses 61 fusion pairs and each EuRoC clip uses 33. Each ETH3D site uses 25 rectified wide-stereo pairs. Factory and EuRoC use the same SGM-derived Temporal SIFT poses in the primary comparison. Their reference trajectories provide separate controls, and ETH3D uses the registered rig poses.

Both networks run with frozen weights. S$^2$M$^2$ uses the S checkpoint, three refinement steps and its stereo validity gate. HITNet uses the bidirectional SceneFlow ONNX export and the inherited 1.5-pixel left--right residual threshold on the original image grid. The export runs at $640\times480$. We resample disparity to the native grid and rescale it horizontally before conversion using $z=fB/d$. Each frontend retains its own confidence convention and all maps use the same crossing thresholds.

\begin{table*}[t]
\centering\small\setlength{\tabcolsep}{6pt}
\caption{$A_5$ (\%) at identical poses and frame splits within each case. U, F and V denote Uniform TSDF, the support-aware Free-space gate, and Verified TSDF. SIFT denotes estimated Temporal SIFT poses. Reference denotes the registered ETH3D trajectory.}
\label{tab:learned-frontends}
\begin{tabular}{@{}ll*{8}{r}@{}}
\toprule
& & \multicolumn{2}{c}{SGM} & \multicolumn{3}{c}{S$^2$M$^2$} & \multicolumn{3}{c}{HITNet} \\
\cmidrule(lr){3-4}\cmidrule(lr){5-7}\cmidrule(l){8-10}
Scene & Poses & U & V & U & F & V & U & F & V \\
\midrule
Factory & SIFT & 16.21 & 28.80 & 43.41 & 47.32 & 47.30 & 6.44 & 17.33 & 17.50 \\
EuRoC V1 & SIFT & 12.39 & 13.37 & 12.40 & 12.22 & 12.22 & 3.14 & 11.46 & 11.60 \\
EuRoC V2 & SIFT & 3.20 & 15.16 & 19.38 & 19.74 & 19.59 & 0.22 & 0.48 & 0.61 \\
ETH3D Delivery & Reference & 9.80 & 29.06 & 50.64 & 51.50 & 51.51 & 4.22 & 9.47 & 9.67 \\
ETH3D Electro & Reference & 3.47 & 13.43 & 22.93 & 24.16 & 24.15 & 0.93 & 1.01 & 1.01 \\
\bottomrule
\end{tabular}

\end{table*}

\begin{figure*}[t]
\centering
\includegraphics[width=\linewidth]{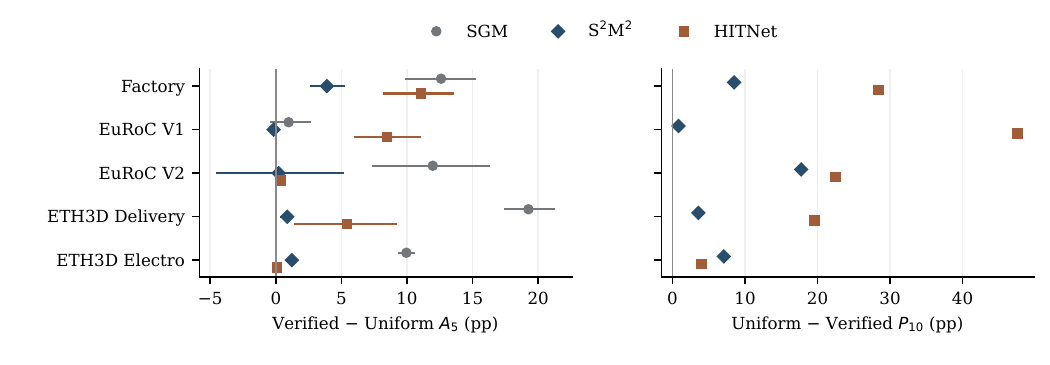}
\caption{Change from Uniform to Verified TSDF on the same depth packets and poses. Left, the shift in $A_5$ and paired 95\% within-clip intervals from blocks of four ordered query views. Right, the reduction in $P_{10}$ for the two neural frontends. Units are percentage points.}
\label{fig:learned-frontends}
\end{figure*}

Both gates keep a subset of disks with their original geometry. A retained first hit therefore lies at the same or a greater depth. If $U$ is Uniform and $V$ is Verified, the decrease in early hits attributable to finite, later depth has the lower bound
\begin{equation}
 \max\big(0,\; P_{10,U}-P_{10,V}-(C_U-C_V)\big).
 \label{eq:retained-early}
\end{equation}
This bound subtracts the maximum fraction that could have left the early-hit category by losing depth. A later hit can still fall outside the 5~cm tolerance.

On Factory, verification raises $A_5$ by 11.06 percentage points with HITNet and by 3.89 points with S$^2$M$^2$ (Table~\ref{tab:learned-frontends}). The paired difference in gains is 7.17 points (95\% within-clip interval 4.81--9.22).

The two ETH3D sites give different results. On Delivery, HITNet gains 5.45 points in $A_5$ while losing 10.96 points in coverage. Its 19.59-point reduction in $P_{10}$ implies that at least 8.63\% of eligible rays return a later finite depth outside the early-hit category by Eq.~\eqref{eq:retained-early}. S$^2$M$^2$ gains 0.87 points in $A_5$ with a coverage loss of 0.09 points. On Electro, HITNet gains only 0.08 points in $A_5$ as $P_{10}$ decreases by 3.97 points. Its direct stereo adapter returns no eligible depth on the two measured query pairs (Table~\ref{tab:learned-direct-stereo}). This control uses different frames from fusion. S$^2$M$^2$ gains 1.22 points in $A_5$ with a 7.08-point reduction in $P_{10}$.

On EuRoC V1 with estimated poses, HITNet gains 8.46 points in $A_5$ and cuts $P_{10}$ by 47.56 points at a coverage cost of 1.68 points. On the same poses, S$^2$M$^2$ has a 0.18-point decrease in $A_5$. The observed $A_5$ of its verified map is 12.22\%, compared with 11.60\% for HITNet.

On V2 with estimated poses, HITNet reduces $P_{10}$ by 22.50 points and loses 20.67 points in coverage. Its $A_5$ increases from 0.22\% to 0.61\%. S$^2$M$^2$ gains 0.21 points (95\% within-clip interval $-4.53$ to $5.18$), reaching 19.59\%. Under the separate reference-pose control, the $A_5$ gains are 0.48 points for HITNet and 8.23 points for S$^2$M$^2$. Thus the effect of the gate also depends on the supplied poses.

Appendix~\ref{app:learned-frontends} reports the full metric and timing tables. Figure~\ref{fig:learned-frontends-views} shows the middle query of each case. The comparison evaluates the geometry stage with fixed network outputs. A native neural SLAM comparison would also vary the pose tracker and map representation.

\section{Discussion}

The two voting rules serve different purposes. The free-space gate removes contradictions with observed rays and accounts for most of the improvement in $A_5$. The support requirement also removes uncontested crossings if there is no affirmative hit. On Delivery Area and Electro, it lowers $P_{10}$ by another 1.61 and 1.36 percentage points while lowering $C$ and $A_5$. Which rule to use depends on the relative cost of an early hit and a ray without depth.

Range matters even where the map has broad coverage. On Delivery Area, verified $A_5$ falls from 87.66\% at 1.5--3~m to 13.83\% at 5--7.8~m. The disparity-to-depth relation in Eq.~\eqref{eq:stereo} gives one reason to expect increased sensitivity to matching errors at long range. Figure~\ref{fig:geometry-v2-examples} also shows how scan support varies within a view. Delivery Area has only 78 reference-supported edge rays, which limits the evidence for boundaries and thin obstacles.

With estimated poses, verification reduces premature hits on both EuRoC clips, with little change in $A_5$ on V1 and a larger gain on V2. The loading-bay perturbations give one explanation for this dependence on the trajectory. When poses are sufficiently noisy, the observations used to vote on a crossing are themselves misregistered. The repeat comparison measures how the supplied poses affect a common mapper. Its confidence intervals describe fixed-clip repeatability and can be degenerate for near-deterministic runs.

The learned-stereo experiment isolates verification from inference and tracking. The interaction changes sign between Delivery and Electro, so the marginal benefit depends on more than the ranking of the frontends by raw $A_5$. A gate can reject a crossing when other views provide contrary observations. It cannot recover a surface that the input observations fail to support. The module accepts calibrated metric depth and poses from both tested networks with frozen weights. A separate integration would be needed for systems that provide scale-ambiguous depth or change earlier poses during graph optimization.

\subsection{Limits of the comparison}
The two ETH3D sites provide first-surface references on scan-supported rays. Inference across sites, particularly for thin obstacles and depth edges, requires more independent scenes. The synthetic perturbations model local errors, while structured drift, time-varying calibration and dynamic obstacles require separate tests. The Merrell-style result characterizes an adaptation in our mapper. Comparisons of native stereo systems and claims about collision avoidance require evaluations of the complete pipelines on the relevant tasks.

\section{Conclusion}
At fixed poses, the free-space gate improves first-hit accuracy over uniform TSDF on three analytic scenes and two scan-referenced sites. Additional support filtering gives fewer early hits on both ETH3D sites and adds at most 0.94 percentage points of $A_5$ beyond that gate on the analytic scenes. With estimated poses, room maps cover most eligible rays while remaining sensitive to stereo and trajectory errors.

Both pretrained stereo frontends yield fewer premature hits after verification on all five primary cases. HITNet gains between 0.08 and 11.06 points in $A_5$ and can lose up to 20.67 points in coverage. S$^2$M$^2$ achieves higher verified $A_5$ in all five head-to-head comparisons. For robot mapping, the appropriate frontend and gate depend on both the accuracy of returned surfaces and the cost of losing depth.

\section{Code and data availability}
The source bundle includes the companion code archive \nolinkurl{stereo_slam_geometry_v2_code.zip}. It contains the geometry implementation, analytic tests, frozen protocols, per-run metrics and reproduction instructions. The three analytic scenes run on a CPU and are generated by the code. The ETH3D runs use the public wide-stereo and evaluation-scan files for Delivery Area and Electro~\cite{eth3d}. Tracker repeatability also uses EuRoC, TartanAir V2 and the comparator builds documented in the archive~\cite{euroc,tartanv2,orb2,rtabmap}. The guide for each learned frontend identifies the exact checkpoint and the commands for generating depth and maps. The script \nolinkurl{learned_frontends_report.py} regenerates the joint comparison from the archived scores without loading either model.

{\small\raggedright

\par}

\onecolumn
\setlength{\parskip}{3pt}
\appendix
\section{Full learned-stereo comparison}
\label{app:learned-frontends}

All mapping tables report ray-based accuracy, coverage and premature hits as percentages. MAE is in centimeters and is conditional on a returned depth. $F^{3D}_5$ is a view-restricted 3D F-score at 5~cm. Edge $A_5$ uses the reference edge mask and is undefined on Electro, where that mask contains zero eligible rays. Map s measures TSDF construction plus the applicable gate and excludes stereo estimation and evaluation. Each case uses the same frames for all eight arms. Reference-pose controls on Factory and EuRoC also reuse their original stereo packets and held-out rays. The S$^2$M$^2$ training data include TartanAir, so Factory is used as a matched mapping control. Physical transfer is assessed on scan-referenced ETH3D and EuRoC.

HITNet was selected after a CPU timing pilot of CREStereo~\cite{crestereo}, before scoring either candidate's maps under this protocol. Factory reuses 61 HITNet measurements after checking the model hash and reproducing the first, middle and last input packets exactly. ETH3D and EuRoC use freshly computed HITNet measurements. Raw stereo uses the same deterministic subset of withheld pairs for all three frontends, and the right-view valid region and metric range define a common reference mask.

The companion tables include the interaction between frontend and verification, defined as the $A_5$ change from Uniform to Verified with HITNet minus the same change with S$^2$M$^2$. We compute paired intervals on sums of eligible-ray counts and accurate-ray differences within resampled query blocks. Each interval conditions on a single clip and its measurements. The CPU timings summarize these runs with their recorded backend settings.

\begin{figure}[htbp]
\centering
\includegraphics[width=\linewidth]{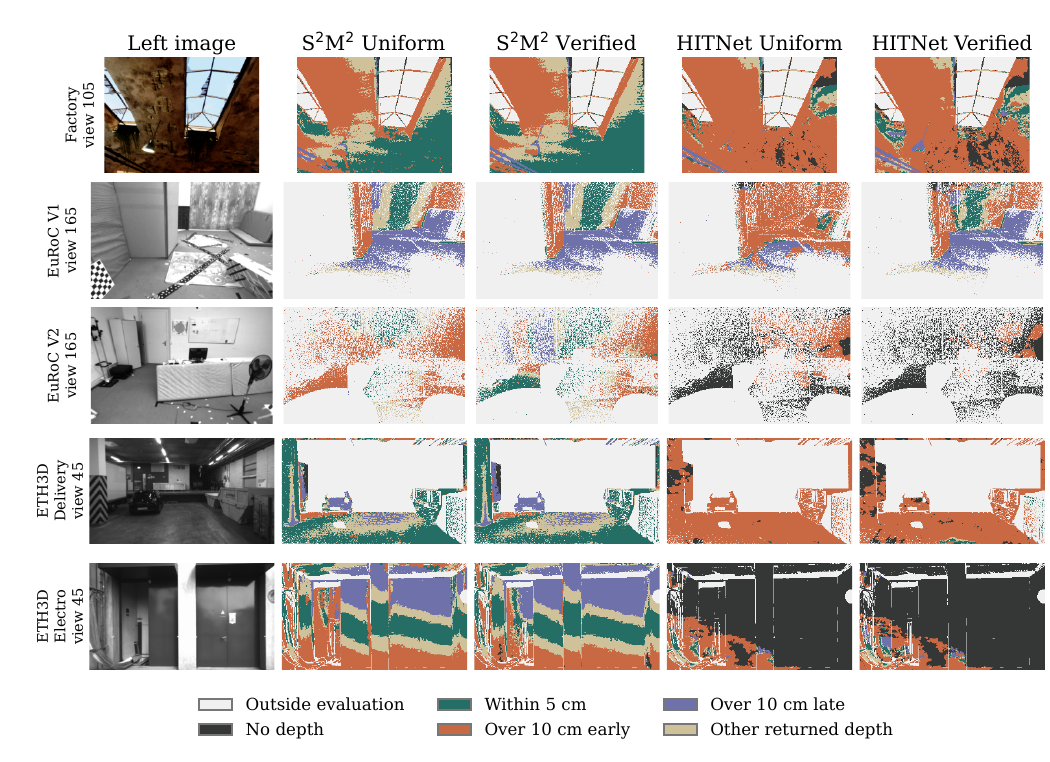}
\caption{Left image and first-hit classification for the middle query of each primary profile. Uniform and Verified use the same reference depth in each row. Pixels without a reference depth in the evaluation range are excluded.}
\label{fig:learned-frontends-views}
\end{figure}

\begin{table}[htbp]
\centering\small\setlength{\tabcolsep}{4.4pt}
\caption{Factory. Varied stereo and fusion with matched inputs.}
\begin{tabular}{@{}ll*{9}{r}@{}}
\toprule
Poses & Variant & $A_2$ & $A_5$ & $A_{10}$ & $C$ & $P_{10}$ & MAE & $F^{3D}_5$ & Edge $A_5$ & Map s \\
\midrule
SIFT & SGM U & 7.05 & 16.21 & 30.52 & 93.20 & 59.10 & 37.91 & 17.31 & 15.29 & 41.61 \\
 & SGM V & 12.68 & 28.80 & 50.12 & 90.71 & 33.76 & 25.36 & 29.10 & 21.35 & 60.00 \\
 & S$^2$M$^2$ U & 22.18 & 43.41 & 61.57 & 97.08 & 29.73 & 27.11 & 42.65 & 19.88 & 22.49 \\
 & S$^2$M$^2$ F & 24.35 & 47.32 & 66.31 & 96.39 & 21.39 & 20.23 & 46.23 & 23.60 & 30.44 \\
 & S$^2$M$^2$ V & 24.36 & 47.30 & 66.28 & 96.22 & 21.24 & 19.91 & 46.22 & 23.59 & 30.82 \\
 & HITNet U & 3.12 & 6.44 & 11.42 & 87.81 & 74.27 & 160.77 & 7.11 & 3.88 & 14.54 \\
 & HITNet F & 8.16 & 17.33 & 28.68 & 83.69 & 49.36 & 83.89 & 18.07 & 13.38 & 23.16 \\
 & HITNet V & 8.24 & 17.50 & 28.95 & 80.56 & 45.88 & 70.18 & 18.52 & 13.42 & 22.37 \\
\addlinespace[3pt]
Reference & SGM U & 12.61 & 26.55 & 40.64 & 93.05 & 50.44 & 33.26 & 28.00 & 23.33 & 21.00 \\
 & SGM V & 18.94 & 41.58 & 65.34 & 90.72 & 21.66 & 19.92 & 41.88 & 34.25 & 33.01 \\
 & S$^2$M$^2$ U & 55.19 & 73.82 & 81.19 & 97.72 & 15.40 & 19.71 & 74.85 & 34.99 & 13.49 \\
 & S$^2$M$^2$ F & 59.73 & 80.23 & 88.10 & 97.17 & 6.36 & 11.11 & 80.93 & 43.64 & 20.07 \\
 & S$^2$M$^2$ V & 59.76 & 80.23 & 88.07 & 97.01 & 6.24 & 10.92 & 80.97 & 43.68 & 21.46 \\
 & HITNet U & 11.75 & 18.96 & 22.65 & 87.95 & 64.02 & 155.01 & 20.27 & 9.40 & 10.86 \\
 & HITNet F & 17.98 & 32.47 & 42.39 & 84.06 & 37.58 & 76.58 & 33.92 & 21.04 & 18.74 \\
 & HITNet V & 18.05 & 32.66 & 42.65 & 81.25 & 34.40 & 64.58 & 34.56 & 21.12 & 18.98 \\
\bottomrule
\end{tabular}

\end{table}
\begin{table}[htbp]
\centering\small\setlength{\tabcolsep}{4.4pt}
\caption{EuRoC V1. Varied stereo and fusion with matched inputs.}
\begin{tabular}{@{}ll*{9}{r}@{}}
\toprule
Poses & Variant & $A_2$ & $A_5$ & $A_{10}$ & $C$ & $P_{10}$ & MAE & $F^{3D}_5$ & Edge $A_5$ & Map s \\
\midrule
SIFT & SGM U & 4.88 & 12.39 & 22.14 & 98.78 & 38.46 & 56.08 & 15.00 & 0.00 & 11.14 \\
 & SGM V & 5.42 & 13.37 & 22.80 & 97.57 & 28.23 & 43.61 & 14.33 & 8.92 & 12.98 \\
 & S$^2$M$^2$ U & 4.41 & 12.40 & 25.23 & 99.34 & 25.47 & 37.32 & 12.10 & 3.82 & 5.26 \\
 & S$^2$M$^2$ F & 4.33 & 12.22 & 24.97 & 99.34 & 24.66 & 35.20 & 11.82 & 5.10 & 6.43 \\
 & S$^2$M$^2$ V & 4.33 & 12.22 & 24.97 & 99.32 & 24.64 & 35.17 & 11.82 & 5.10 & 6.57 \\
 & HITNet U & 1.22 & 3.14 & 6.82 & 97.01 & 79.03 & 147.46 & 5.40 & 1.27 & 7.21 \\
 & HITNet F & 5.17 & 11.46 & 21.72 & 96.29 & 32.80 & 41.52 & 13.88 & 3.18 & 9.20 \\
 & HITNet V & 5.22 & 11.60 & 21.99 & 95.33 & 31.47 & 38.76 & 14.13 & 3.18 & 9.01 \\
\addlinespace[3pt]
Reference & SGM U & 6.30 & 16.21 & 33.36 & 99.57 & 57.09 & 56.22 & 26.50 & 0.00 & 7.02 \\
 & SGM V & 6.84 & 17.25 & 34.37 & 97.40 & 37.68 & 38.38 & 26.03 & 12.10 & 10.14 \\
 & S$^2$M$^2$ U & 9.30 & 20.99 & 38.90 & 99.94 & 45.78 & 33.91 & 29.99 & 0.00 & 4.44 \\
 & S$^2$M$^2$ F & 9.33 & 20.41 & 37.71 & 98.42 & 33.65 & 29.98 & 29.80 & 1.91 & 5.68 \\
 & S$^2$M$^2$ V & 9.33 & 20.41 & 37.70 & 98.40 & 33.62 & 29.95 & 29.80 & 1.91 & 6.58 \\
 & HITNet U & 2.41 & 6.22 & 11.09 & 98.05 & 85.21 & 161.23 & 9.96 & 0.00 & 3.31 \\
 & HITNet F & 6.22 & 14.68 & 29.03 & 96.53 & 43.55 & 39.69 & 21.79 & 1.27 & 7.73 \\
 & HITNet V & 6.23 & 14.71 & 29.09 & 95.51 & 42.48 & 37.71 & 21.94 & 1.27 & 6.35 \\
\bottomrule
\end{tabular}

\end{table}
\begin{table}[htbp]
\centering\small\setlength{\tabcolsep}{4.4pt}
\caption{EuRoC V2. Varied stereo and fusion with matched inputs.}
\begin{tabular}{@{}ll*{9}{r}@{}}
\toprule
Poses & Variant & $A_2$ & $A_5$ & $A_{10}$ & $C$ & $P_{10}$ & MAE & $F^{3D}_5$ & Edge $A_5$ & Map s \\
\midrule
SIFT & SGM U & 1.16 & 3.20 & 6.82 & 96.15 & 84.73 & 144.83 & 5.09 & 0.00 & 12.64 \\
 & SGM V & 6.19 & 15.16 & 28.50 & 89.36 & 40.31 & 51.57 & 21.69 & 23.77 & 17.39 \\
 & S$^2$M$^2$ U & 9.61 & 19.38 & 34.99 & 99.05 & 54.36 & 60.86 & 23.27 & 25.41 & 9.11 \\
 & S$^2$M$^2$ F & 9.07 & 19.74 & 38.61 & 98.01 & 36.75 & 36.13 & 24.21 & 18.85 & 11.27 \\
 & S$^2$M$^2$ V & 8.99 & 19.59 & 38.45 & 97.88 & 36.61 & 35.27 & 24.10 & 18.85 & 11.31 \\
 & HITNet U & 0.08 & 0.22 & 0.49 & 53.32 & 51.50 & 279.41 & 0.56 & 0.00 & 2.76 \\
 & HITNet F & 0.19 & 0.48 & 1.00 & 49.83 & 47.10 & 259.86 & 1.15 & 0.00 & 3.48 \\
 & HITNet V & 0.24 & 0.61 & 1.27 & 32.65 & 29.00 & 203.54 & 1.65 & 0.00 & 3.38 \\
\addlinespace[3pt]
Reference & SGM U & 1.41 & 4.07 & 7.21 & 96.56 & 85.96 & 140.54 & 5.74 & 0.00 & 12.10 \\
 & SGM V & 9.60 & 22.71 & 36.03 & 89.63 & 38.24 & 50.41 & 31.39 & 25.41 & 15.74 \\
 & S$^2$M$^2$ U & 13.74 & 27.60 & 42.81 & 99.41 & 50.80 & 57.08 & 31.77 & 25.41 & 5.79 \\
 & S$^2$M$^2$ F & 17.44 & 36.12 & 56.19 & 98.51 & 27.34 & 29.42 & 43.04 & 25.41 & 7.69 \\
 & S$^2$M$^2$ V & 17.30 & 35.83 & 55.89 & 98.41 & 27.14 & 29.00 & 42.77 & 25.41 & 7.67 \\
 & HITNet U & 0.10 & 0.24 & 0.53 & 53.48 & 51.94 & 271.90 & 0.62 & 0.00 & 0.97 \\
 & HITNet F & 0.23 & 0.56 & 1.16 & 49.22 & 46.60 & 248.88 & 1.31 & 0.00 & 1.80 \\
 & HITNet V & 0.30 & 0.72 & 1.48 & 31.56 & 28.12 & 185.77 & 1.90 & 0.00 & 1.74 \\
\bottomrule
\end{tabular}

\end{table}
\begin{table}[htbp]
\centering\small\setlength{\tabcolsep}{4.4pt}
\caption{ETH3D Delivery. Varied stereo and fusion with matched inputs.}
\begin{tabular}{@{}ll*{9}{r}@{}}
\toprule
Poses & Variant & $A_2$ & $A_5$ & $A_{10}$ & $C$ & $P_{10}$ & MAE & $F^{3D}_5$ & Edge $A_5$ & Map s \\
\midrule
Reference & SGM U & 6.45 & 9.80 & 12.92 & 99.61 & 85.95 & 87.93 & 12.94 & 0.00 & 20.21 \\
 & SGM V & 15.07 & 29.06 & 45.09 & 97.83 & 19.15 & 23.53 & 45.16 & 1.28 & 33.42 \\
 & S$^2$M$^2$ U & 19.09 & 50.64 & 80.06 & 99.33 & 10.55 & 8.13 & 69.62 & 34.62 & 12.54 \\
 & S$^2$M$^2$ F & 19.49 & 51.50 & 81.05 & 99.30 & 7.06 & 7.62 & 70.54 & 43.59 & 17.15 \\
 & S$^2$M$^2$ V & 19.51 & 51.51 & 81.05 & 99.25 & 6.98 & 7.60 & 70.56 & 43.59 & 17.00 \\
 & HITNet U & 1.51 & 4.22 & 4.99 & 88.46 & 83.44 & 307.15 & 5.64 & 0.00 & 7.48 \\
 & HITNet F & 3.13 & 9.47 & 12.86 & 85.42 & 72.12 & 241.39 & 13.28 & 0.00 & 12.56 \\
 & HITNet V & 3.22 & 9.67 & 13.17 & 77.50 & 63.85 & 215.37 & 14.22 & 0.00 & 8.95 \\
\bottomrule
\end{tabular}

\end{table}
\begin{table}[htbp]
\centering\small\setlength{\tabcolsep}{4.4pt}
\caption{ETH3D Electro. Varied stereo and fusion with matched inputs.}
\begin{tabular}{@{}ll*{9}{r}@{}}
\toprule
Poses & Variant & $A_2$ & $A_5$ & $A_{10}$ & $C$ & $P_{10}$ & MAE & $F^{3D}_5$ & Edge $A_5$ & Map s \\
\midrule
Reference & SGM U & 1.41 & 3.47 & 6.50 & 99.90 & 92.39 & 106.09 & 5.78 & -- & 6.74 \\
 & SGM V & 5.59 & 13.43 & 25.65 & 98.30 & 33.67 & 31.30 & 21.48 & -- & 11.48 \\
 & S$^2$M$^2$ U & 9.62 & 22.93 & 43.38 & 99.88 & 33.16 & 16.67 & 26.98 & -- & 5.74 \\
 & S$^2$M$^2$ F & 10.12 & 24.16 & 45.72 & 99.48 & 26.15 & 12.45 & 28.22 & -- & 8.28 \\
 & S$^2$M$^2$ V & 10.12 & 24.15 & 45.71 & 99.39 & 26.08 & 12.41 & 28.21 & -- & 7.52 \\
 & HITNet U & 0.38 & 0.93 & 1.99 & 18.27 & 15.28 & 94.23 & 3.13 & -- & 1.84 \\
 & HITNet F & 0.41 & 1.01 & 2.15 & 18.08 & 14.30 & 89.24 & 3.54 & -- & 2.91 \\
 & HITNet V & 0.40 & 1.01 & 2.17 & 15.16 & 11.31 & 55.00 & 3.72 & -- & 3.56 \\
\bottomrule
\end{tabular}

\end{table}

\begin{table}[htbp]
\centering\small\setlength{\tabcolsep}{4.5pt}
\caption{Direct stereo on the same subsample of held-out pairs. $A_5$ is in percent, MAE is in centimeters, and CPU wall time per pair is the median after a warm-up. A dash means the frontend returned no eligible depth. Image decoding and rig rectification are outside these timings.}
\label{tab:learned-direct-stereo}
\begin{tabular}{@{}lr*{9}{r}@{}}
\toprule
& & \multicolumn{3}{c}{SGM} & \multicolumn{3}{c}{S$^2$M$^2$} & \multicolumn{3}{c}{HITNet} \\
\cmidrule(lr){3-5}\cmidrule(lr){6-8}\cmidrule(l){9-11}
Scene & Pairs & $A_5$ & MAE & s/pair & $A_5$ & MAE & s/pair & $A_5$ & MAE & s/pair \\
\midrule
Factory & 5 & 35.52 & 18.45 & 0.39 & 74.98 & 9.34 & 17.78 & 27.21 & 54.75 & 7.39 \\
EuRoC V1 & 8 & 16.34 & 37.79 & 0.33 & 17.79 & 30.62 & 21.44 & 9.27 & 51.48 & 17.45 \\
EuRoC V2 & 8 & 9.37 & 44.84 & 0.25 & 26.96 & 26.01 & 23.88 & 0.15 & 215.59 & 15.17 \\
ETH3D Delivery & 2 & 21.01 & 30.15 & 0.63 & 60.33 & 6.96 & 19.65 & 12.32 & 104.76 & 28.49 \\
ETH3D Electro & 2 & 8.65 & 35.66 & 0.27 & 23.58 & 11.99 & 22.11 & 0.00 & -- & 16.42 \\
\bottomrule
\end{tabular}

\end{table}

\clearpage

\section{Geometry revision on frozen historical inputs}
\label{app:kernel-history}
The original gradient stencil mixed one- and two-voxel differences without accounting for their different spans. The disk renderer rejected grazing rays using a fixed denominator cutoff of 0.075 and used a projected window that could miss valid peripheral hits. Table~\ref{tab:geometry-v2-kernels} compares the two kernels on identical stored stereo data and poses. Effects vary by sequence. Appendix scores preserve the kernel version stated in their captions and surrounding text. The temporal-SIFT V1 accuracy change was \(\ArchivedVOneDelta\) percentage points with the archived renderer; the corrected result appears in Table~\ref{tab:geometry-v2-estimated}.

\begin{table}[htbp]
\centering\small
\caption{Geometry correction on frozen historical inputs. The same stereo evidence and camera poses are used before and after the correction. $A_5$ is in percent.}
\label{tab:geometry-v2-kernels}
\begin{tabular}{@{}lrrr@{}}
\toprule
Legacy profile & Before & After & Change (pp) \\
\midrule
Leica V1 & 13.75 & 13.77 & +0.02 \\
Leica V2 & 16.66 & 16.82 & +0.16 \\
AFRL & 15.14 & 14.57 & -0.57 \\
Corridor & 82.64 & 85.19 & +2.55 \\
Tabuhan & 96.54 & 97.02 & +0.48 \\
Room & 86.55 & 87.87 & +1.32 \\
\bottomrule
\end{tabular}

\end{table}

\section{Historical optical-flow tracker and optional surface feedback}
The original stereo prototype tracked temporal landmarks with forward--backward pyramidal optical flow. PnP with RANSAC initialized its pose estimate. For a point $X$, set $[x,y,z]^\top=R_i^\top(X-t_i)$ and define
\begin{equation}
 h(X,T_i)=
 \begin{bmatrix}f x/z + c_x\\ f y/z + c_y\\ f(x-B)/z+c_x\end{bmatrix},\qquad
 \widehat T_i=\arg\min_{T_i}\sum_k\log\!\left(1+\frac{\| y_{ik}-h(X_k,T_i)\|^2}{s^2}\right).
 \label{eq:pose}
\end{equation}
Here $y_{ik}$ includes the measured left coordinates and a right coordinate reconstructed from the tracked feature's stereo depth. The local implementation reselects landmarks at each iteration using $z>0.30$~m and residual norm below 5~px, takes up to four damped reweighted steps with $s=1.1$~px, and stops before applying an excessive update. Stereo landmarks and recent descriptors support recovery. The historical surface feedback ablation operated on this tracker.

In the feedback ablation, every third localized frame adds high-confidence surface samples to a cache. A frame uses samples from at most the preceding 20 stereo pair indices. The active set takes the last five cached entries. The current point $p=R_i x+t_i$ is matched to an earlier point $q$ within 6.5~cm with compatible normals. At the visual solution, the point-to-plane error is $r=n^\top(q-p)$. A small world-frame update about the camera center has Jacobian and approximate variance
\begin{equation}
 J=\begin{bmatrix}((p-t_i)\times n)^\top & n^\top\end{bmatrix},\qquad
 v=\big(n^\top R_i K^{-1}\widetilde u\big)^2\sigma_z^2 + (0.75\sigma_q)^2+(0.011\,\mathrm m)^2.
 \label{eq:feedback}
\end{equation}
Residual weights are $[v(1+r^2/(1.65^2v))]^{-1}$. Define $J_s$ by dividing the rotation columns of $J$ by 1.6~m and write $J_s^\top WJ_s=U\Lambda U^\top$. In scaled coordinates, the update sums the retained eigendirections, with coefficient $u_k^\top J_s^\top Wr/(\lambda_k+67000)$ for $\lambda_k>0.026\lambda_{\max}$. The code requires at least four such modes, caps the proposed rotation and translation at 0.008~rad and 0.018~m, and applies a factor of 0.65. A median reprojection guard of 0.10~px applies when more than 40 landmarks are available. The cache inherits earlier pose errors, which can feed back into tracking.

\section{Archived protocol and original ablations}\label{app:archived}
These tables preserve the original renderer and experiment outputs for traceability. The updated kernel uses the same inputs for the matched replays summarized in Table~\ref{tab:geometry-v2-kernels}. \texttt{archived-metrics} contains the original metrics and \texttt{corrected-replays} contains the new scores.

\subsection{Data and split}
\begin{itemize}
\item \textbf{Room.} 121 virtual stereo pairs on a closed trajectory past thin table legs, boxes, wall fixtures, and low-texture patches. RGB and exact first-surface depth are computed from analytic geometry. Twelve test cameras are displaced from the training trajectory. The baseline is 0.16~m and the calibration is $640\times448$ pixels with $f=435$ pixels.
\item \textbf{Corridor.} 121 pairs on an outward and return trajectory through a different analytic scene with thin furniture, distant walls, and exposure changes. Both cameras receive deterministic gain and gamma variation. Twelve displaced test cameras provide exact depth. The calibration is shared with Room.
\item \textbf{Tabuhan P1.} 200 virtual RGB stereo pairs generated from the Wildflow reef reconstruction at 10~Hz with a 0.18~m baseline. Twelve displaced test cameras query the Wildflow model. This comparison measures consistency with a photogrammetric 3DGS reference and inherits its geometry. An independent physical comparison would require survey data.
\item \textbf{AFRL Bus Outside.} Real synchronized stereo within the cached 41--103~s segment. The stereo replay contains 620 time slots. The slice with indices congruent to $3$ modulo $5$ is withheld from tracking and map updates, leaving 496 input pairs. Evaluation triangulates sparse features across withheld images using the published COLMAP trajectory. Images used to estimate the cached epipolar correction are excluded from the depth probes. The COLMAP world scale is checked separately.
\end{itemize}
Depth evaluation uses reference depths between 0.55 and 7.8~m, expressed in the applicable reference scale. The TSDF, voxel, and surfel runs consume the same stereo measurements and sample every third localized frame, with the last frame included. Dense novel views use 480 pixels of horizontal resolution. AFRL sparse probes are sampled at a width of 600 pixels. All dense analytic and Wildflow map outputs are transformed using one rigid alignment estimated from the first 15 training poses and their camera axes. AFRL also uses a separately reported similarity alignment for its sparse reference depths. The experiment uses passive stereo, without IMU, RGB-D or LiDAR inputs, and treats scenes as static.

\subsection{Metrics and controls}
Depth metrics use Eq.~\eqref{eq:metrics}. The legacy JSON key \verb|false_free_space_10| stores the premature-hit rate.

For localization we report registered pose fraction, translation ATE RMSE under a whole-trajectory rigid alignment, fixed-prefix rigid error, similarity-aligned error, and 1~s translation and rotation RPE. Whole-trajectory ATE uses only the indices common to the variants and the reference. RPE compares relative transformations at time gaps within 0.12~s of one second. Similarity alignment is diagnostic and allows a change of scale.

The voxel baseline averages stereo endpoints in one 3.5~cm voxel and attaches a tangent disk. Direct robust surfels also use confidence, recent cross-view agreement, and signed normal bins, with consistent free-space voting before aggregation. Uniform TSDF uses the same grid spacing, stereo samples, and disk renderer as verified TSDF. The shared-pose comparison between the two TSDF variants isolates zero-crossing validation. The archived two-camera, fine-resolution reef map is also rendered at the exact same held-out viewpoints with its own existing Gaussian renderer. It is a system comparison against the previous result.

\section{Archived synthetic and underwater results}
\begin{figure}[t]
\centering
\includegraphics[width=\linewidth]{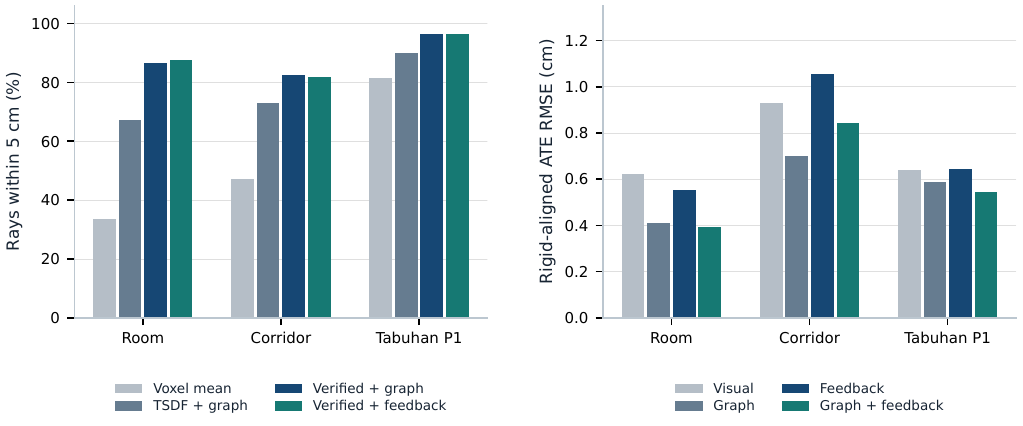}
\caption{Controlled in-workspace comparisons. Left, geometric recall counts missing depth as failure. Right, rigid-aligned ATE separates the visual, loop-closure and local-feedback variants. AFRL uses a separate sparse and scale-audited protocol.}
\label{fig:metrics}
\end{figure}

\subsection{Depth accuracy and coverage}
In Room, uniform TSDF plus the pose graph answers 99.66\% of the held-out rays, with 67.32\% within 5~cm. Verification yields 99.31\% coverage and 86.55\% within 5~cm. The premature-hit rate falls from 25.65\% to 4.64\%. With surface feedback, 87.52\% of rays fall within 5~cm. The robust direct surfel map often still has more than one possible surface on a ray. The visibility constraint on volumetric crossings addresses this accumulation of foreground outliers.

In Corridor, graph-corrected verification raises $A_{5\mathrm{cm}}$ from 72.86\% to 82.64\%. The combination with surface feedback reaches 82.03\%. In Tabuhan, verification raises $A_{5\mathrm{cm}}$ from 89.86\% to 96.54\% with identical poses. The specialized reef 3DGS reaches 96.67\% against the Wildflow proxy and has lower conditional depth MAE. The generic verified map uses about eight thousand crossings. The earlier reef map uses 994,892 Gaussians and retains finer relief detail.

\begin{figure}[t]
\centering
\includegraphics[width=\linewidth]{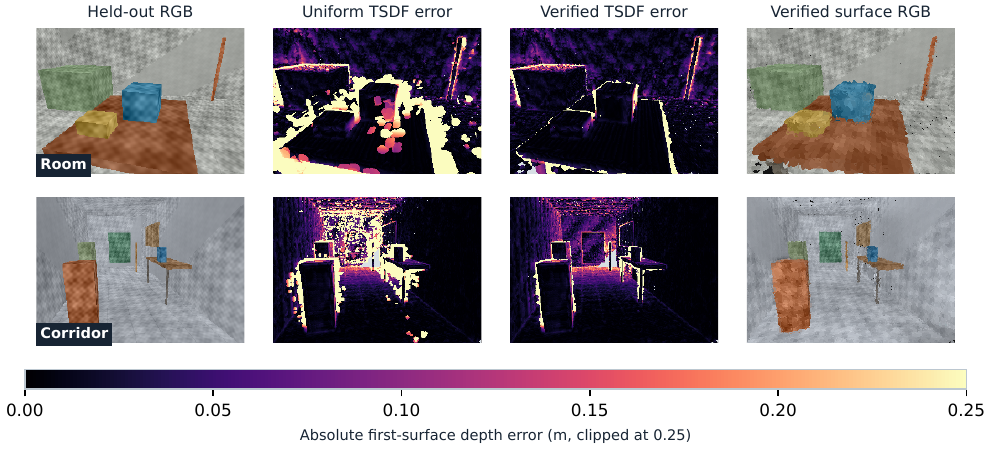}
\caption{Held-out RGB, depth errors, and our RGB surface rendering in Room and Corridor. Heatmaps use a common scale. Pale gray denotes missing predicted depth or reference depth outside the evaluation range. Both TSDF variants use graph-corrected poses.}
\label{fig:geometry}
\end{figure}

\begin{table}[!htbp]
\centering\small\setlength{\tabcolsep}{3.6pt}
\caption{Dense held-out results. $C$, $A_2$, $A_5$, edge $A_5$, and $P_{10}$ are percentages. Error thresholds and MAE are in centimeters. Count is the number of voxel means, surfels, zero crossings, or main-layer Gaussians, according to the method. The earlier terrain map can also render a fallback layer.}
\label{tab:dense}
\begin{tabular}{@{}llrrrrrrr@{}}
\toprule
Scene & Method & $C$ & $A_2$ & $A_5$ & Edge $A_5$ & $P_{10}$ & MAE & Count \\
\midrule
Room & Voxel mean & 99.56 & 21.49 & 33.58 & 19.84 & 36.69 & 29.25 & 284,579 \\
 & Uniform TSDF & 99.57 & 39.53 & 66.94 & 25.88 & 25.35 & 29.51 & 175,561 \\
 & Direct robust surfels & 99.61 & 21.57 & 37.70 & 22.60 & 30.60 & 23.83 & 418,049 \\
 & Uniform TSDF + graph & 99.66 & 43.63 & 67.32 & 26.98 & 25.65 & 30.03 & 175,782 \\
 & Verified TSDF + graph & 99.31 & 57.75 & 86.55 & 46.96 & 4.64 & 6.47 & 157,585 \\
 & Verified TSDF + graph + feedback & 99.28 & 60.23 & 87.52 & 47.98 & 4.56 & 6.36 & 157,142 \\
\addlinespace[3pt]
Corridor & Voxel mean & 99.80 & 23.46 & 47.25 & 10.32 & 34.15 & 17.27 & 178,329 \\
 & Uniform TSDF & 99.66 & 53.38 & 73.07 & 28.92 & 19.66 & 14.30 & 121,604 \\
 & Direct robust surfels & 99.79 & 16.79 & 42.56 & 9.23 & 36.08 & 17.26 & 281,431 \\
 & Uniform TSDF + graph & 99.63 & 56.58 & 72.86 & 29.30 & 19.83 & 14.29 & 121,616 \\
 & Verified TSDF + graph & 99.50 & 61.84 & 82.64 & 41.37 & 6.89 & 5.77 & 99,009 \\
 & Verified TSDF + graph + feedback & 99.51 & 61.67 & 82.03 & 42.45 & 7.19 & 5.87 & 99,160 \\
\addlinespace[3pt]
Tabuhan P1 & Voxel mean & 99.41 & 45.83 & 81.43 & 18.23 & 9.05 & 4.68 & 19,822 \\
 & Uniform TSDF & 99.50 & 81.84 & 90.61 & 26.83 & 7.70 & 3.20 & 12,658 \\
 & Direct robust surfels & 99.16 & 50.82 & 87.47 & 26.45 & 5.47 & 3.48 & 68,810 \\
 & Uniform TSDF + graph & 99.52 & 77.90 & 89.86 & 25.58 & 8.36 & 3.63 & 12,651 \\
 & Verified TSDF + graph & 99.06 & 82.08 & 96.54 & 43.76 & 0.93 & 1.37 & 8,115 \\
 & Verified TSDF + graph + feedback & 98.89 & 85.37 & 96.60 & 45.24 & 0.77 & 1.26 & 8,067 \\
 & Earlier terrain 3DGS & 99.18 & 89.08 & 96.67 & 51.57 & 0.41 & 1.06 & 994,892 \\
\addlinespace[3pt]
\bottomrule
\end{tabular}

\end{table}

\subsection{Voxel size and stereo sampling density}
At equal input sampling, 3.5~cm gives the highest mean $A_2$ and $A_5$ across the three dense tests in Table~\ref{tab:resolution}. A 2.0~cm grid improves $A_2$ on the reef proxy, where the observations cover a shallow, textured relief. It reduces $A_5$ in Room from 86.55\% to 67.77\%. Grid spacing also changes the truncation band and disk radius, so this is a joint resolution sensitivity test. The 5.5~cm grid slightly improves indoor $A_5$ while reducing indoor $A_2$. The implementation processes large volumes in overlapping slabs and assigns each crossing to the slab containing its first voxel.

\begin{table}[htbp]
\centering\small\setlength{\tabcolsep}{4.6pt}
\caption{Grid-spacing sensitivity for verified TSDF with identical graph poses. Scene entries are $A_2$ / $A_5$ in percent. Means give equal weight to each scene.}
\label{tab:resolution}
\begin{tabular}{@{}rrrrrrr@{}}
\toprule
Grid (cm) & Room & Corridor & Tabuhan & Mean $A_2$ & Mean $A_5$ & Mean $C$ \\
\midrule
2.0 & 46.77 / 67.77 & 58.37 / 75.94 & 86.08 / 96.76 & 63.74 & 80.15 & 99.19 \\
3.5 & 57.75 / 86.55 & 61.84 / 82.64 & 82.08 / 96.54 & 67.22 & 88.58 & 99.29 \\
5.5 & 55.42 / 87.04 & 59.29 / 83.15 & 76.27 / 95.31 & 63.66 & 88.50 & 99.25 \\
\bottomrule
\end{tabular}

\end{table}

\begin{table}[htbp]
\centering\small
\caption{Paired circular-block bootstrap for the verification gain in per-view $A_5$, in percentage points. We resample blocks of three neighboring views, using 6,000 replicates. The intervals describe view sensitivity within these sequences.}
\label{tab:boot}
\begin{tabular}{@{}lrr@{}}
\toprule
Scene & Mean gain & 95\% interval \\
\midrule
Room & +19.23 & [+18.33, +20.14] \\
Corridor & +9.60 & [+4.18, +15.34] \\
Tabuhan P1 & +6.59 & [+0.22, +15.19] \\
\bottomrule
\end{tabular}

\end{table}

\subsection{Localization and the value of feedback}
All 938 supplied frames are tracked in the standard replay. In Room, the rigid-aligned ATE falls from 6.24~mm for visual tracking to 4.11~mm with the graph and 3.94~mm with both the graph and surface feedback. Whole-trajectory ATE in Corridor is 9.31, 7.00, and 8.43~mm for the same three variants. Surface feedback reduces Room error further and increases Corridor error compared with the graph. Tabuhan's graph and feedback improve jointly aligned ATE. Its fixed-prefix error is smaller for the visual track than for graph-only, illustrating the sensitivity of short near-planar trajectories to the world frame chosen for anchoring.

We also blanked stereo at indices 32--34 and 69--76 in Room. The default tracked all 110 remaining pairs, supplied zero poses inside the two blackouts, and recovered at the first visible frame in each case. The recovered path had 1.77~cm rigid-aligned RMSE, compared with 0.41~cm without interruptions. This controlled test exercises short tracking loss and reacquisition while the camera is moving.

\begin{table}[!htbp]
\centering\small\setlength{\tabcolsep}{4.8pt}
\caption{Trajectory errors in centimeters and degrees. SE(3) fits a rigid transformation across the common path, Prefix fits the first 15 poses, and Sim(3) permits rescaling. AFRL errors refer to its COLMAP reconstruction.}
\label{tab:poses}
\begin{tabular}{@{}llrrrrrr@{}}
\toprule
Scene & Tracking variant & Poses & SE(3) & Prefix & Sim(3) & RPE cm & RPE $^\circ$ \\
\midrule
Room & Visual & 121/121 & 0.62 & 1.53 & 0.61 & 0.58 & 0.081 \\
 & Visual + graph & 121/121 & 0.41 & 1.01 & 0.39 & 0.55 & 0.094 \\
 & Visual + feedback & 121/121 & 0.55 & 1.12 & 0.55 & 0.49 & 0.078 \\
 & Visual + graph + feedback & 121/121 & 0.39 & 0.82 & 0.38 & 0.47 & 0.084 \\
\addlinespace[3pt]
Corridor & Visual & 121/121 & 0.93 & 1.28 & 0.77 & 0.54 & 0.097 \\
 & Visual + graph & 121/121 & 0.70 & 1.06 & 0.32 & 0.53 & 0.096 \\
 & Visual + feedback & 121/121 & 1.06 & 1.44 & 0.77 & 0.69 & 0.111 \\
 & Visual + graph + feedback & 121/121 & 0.84 & 1.30 & 0.29 & 0.65 & 0.115 \\
\addlinespace[3pt]
Tabuhan P1 & Visual & 200/200 & 0.64 & 0.87 & 0.42 & 0.26 & 0.131 \\
 & Visual + graph & 200/200 & 0.59 & 1.20 & 0.26 & 0.26 & 0.124 \\
 & Visual + feedback & 200/200 & 0.65 & 0.81 & 0.45 & 0.26 & 0.123 \\
 & Visual + graph + feedback & 200/200 & 0.54 & 1.00 & 0.24 & 0.26 & 0.117 \\
\addlinespace[3pt]
AFRL Bus Outside & Visual & 496/496 & 37.00 & 79.63 & 1.32 & 2.50 & 0.271 \\
 & Visual + graph & 496/496 & 37.00 & 79.63 & 1.32 & 2.50 & 0.271 \\
 & Visual + feedback & 496/496 & 37.05 & 79.69 & 1.31 & 2.50 & 0.271 \\
 & Visual + graph + feedback & 496/496 & 37.05 & 79.69 & 1.31 & 2.50 & 0.271 \\
\addlinespace[3pt]
\bottomrule
\end{tabular}

\end{table}

\begin{figure}[htbp]
\centering
\includegraphics[width=\linewidth]{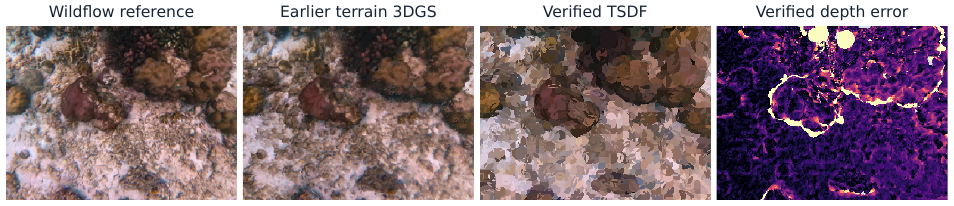}
\caption{One Tabuhan held-out viewpoint. Wildflow / Sweet Corals, CC BY 4.0~\cite{wildflow}, supplies the reference and the scene used to generate stereo RGB. The earlier terrain 3DGS is an in-workspace baseline. The error image for verified TSDF uses a range of 0--9~cm and a gray missing-data mask.}
\label{fig:reef}
\end{figure}

\subsection{Real underwater stereo and reference scale}
AFRL uses a true stereo recording and an approximate COLMAP reference. That reference is derived from images and required a similarity gauge for sparse depth comparisons. We report rigid and similarity trajectory errors side by side. The scale is inferred from the matched camera path and reflects a discrepancy between reconstructions whose physical cause requires independent calibration. Sparse triangulated depths are concentrated in textured regions with sufficiently reliable temporal matches. Their accuracy and completeness apply to the tested rays.

The default achieved 496 of 496 poses and accepted zero loop edges in this clip. Rigid-aligned position RMSE is 37.00~cm. A similarity factor of 0.778 reduces the RMSE to 1.32~cm in COLMAP units. An independent equal-pixel check on 586 withheld matches gave a median ratio of 0.745 between triangulated and stereo depth. The two estimates identify sizable scale disagreement and also differ from each other. On 9,602 depth probes in 32 withheld views, verification increases $A_{10}$ from 0.70\% to 43.30\% and lowers premature hits from 99.16\% to 13.56\% at 97.77\% depth coverage. The conditional MAE is still 20.28~cm in the reference scale. Coverage alone would substantially overstate geometric quality in this sequence.

\begin{table}[htbp]
\centering\small
\caption{AFRL held-out sparse depth after similarity alignment. Lengths use the reference reconstruction's scale. These rays are a proxy for mapping quality in the real clip.}
\label{tab:afrl}
\begin{tabular}{@{}lrrrrr@{}}
\toprule
Method & $C$ (\%) & $A_5$ (\%) & $A_{10}$ (\%) & MAE (cm) & $P_{10}$ (\%) \\
\midrule
Voxel mean & 99.98 & 0.50 & 1.57 & 87.09 & 98.28 \\
Uniform TSDF & 99.99 & 0.12 & 0.70 & 90.72 & 99.16 \\
Direct robust surfels & 99.95 & 1.94 & 4.63 & 79.14 & 94.55 \\
Uniform TSDF + graph & 99.99 & 0.12 & 0.70 & 90.72 & 99.16 \\
Verified TSDF + graph & 97.77 & 15.14 & 43.30 & 20.28 & 13.56 \\
Verified TSDF + graph + feedback & 97.67 & 14.34 & 43.62 & 19.89 & 12.50 \\
\bottomrule
\end{tabular}

\end{table}

\begin{figure}[htbp]
\centering
\includegraphics[width=.98\linewidth]{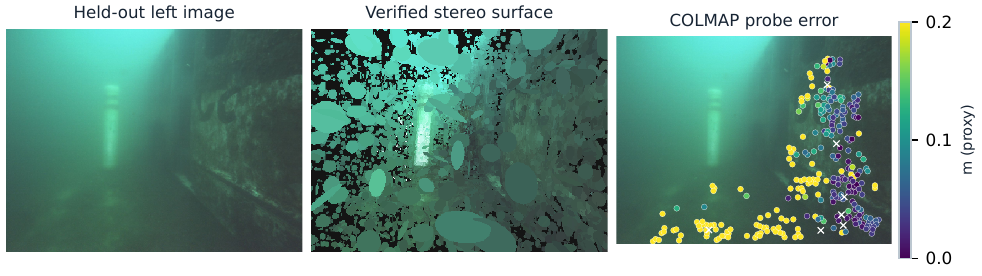}
\caption{Actual AFRL RGB frame, our surface visualization, and errors on the sparse withheld COLMAP probes. White crosses on the right denote missing model depths.}
\label{fig:afrl}
\end{figure}

\section{Published context for the archived comparisons}
\begin{figure}[htbp]
\centering
{\small\makebox[.245\linewidth]{RGB reference}\makebox[.245\linewidth]{MonoGS}%
\makebox[.245\linewidth]{Photo-SLAM}\makebox[.245\linewidth]{Stereo-GS}\par}\smallskip
\includegraphics[width=\linewidth]{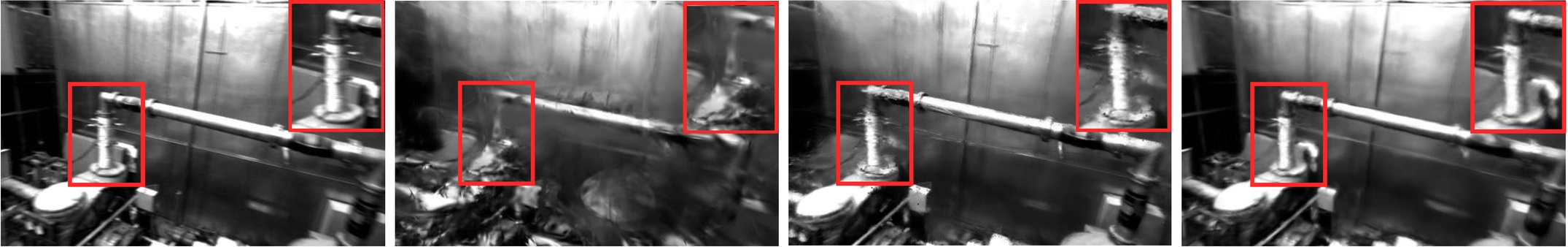}
\caption{Published comparison on EuRoC MH\_03. Cropped and relabeled from Figure 4 of Park et al.~\cite{stereogs}, \emph{Electronics} 14(22), 4436, CC BY 4.0. The inset crops and red boxes are from the authors. Our own reconstructions appear in Figures~\ref{fig:geometry}, \ref{fig:reef}, and \ref{fig:afrl}.}
\label{fig:prior}
\end{figure}

ORB-SLAM3 and Photo-SLAM provide reference points for sparse localization and stereo Gaussian rendering, respectively. AERGS-SLAM addresses exposure changes through learned features and radiometry, whereas our corridor test uses deterministic perturbations and local contrast normalization. SurfSLAM's additional sensors address observability in genuinely low-texture underwater scenes. Our tests investigate which surface representation makes better use of the same passive stereo observations. Table~\ref{tab:prior} records the different objectives and evaluation conditions. Figure~\ref{fig:prior} shows published image comparisons on EuRoC.

\begin{table}[htbp]
\centering\small\setlength{\tabcolsep}{5pt}
\caption{Scope of results from previous work. Internal accuracy differences in Tables~\ref{tab:dense}--\ref{tab:afrl} use matched inputs and evaluation rays. Published results below keep their datasets, sensors and definitions.}
\label{tab:prior}
\begin{tabular}{@{}>{\raggedright\arraybackslash}p{.21\linewidth}>{\raggedright\arraybackslash}p{.27\linewidth}>{\raggedright\arraybackslash}p{.47\linewidth}@{}}
\toprule
System & Relevant input and representation & Evaluation evidence relevant to robotics\\
\midrule
ORB-SLAM3~\cite{orb} & Stereo visual and stereo--inertial modes, sparse landmarks & Metric pose and loop closure on EuRoC. Table II reports 3.5~cm mean ATE for stereo plus IMU.\\
Photo-SLAM~\cite{photo} & ORB-SLAM3 with Gaussian appearance, including stereo & Reports pose and visual rendering results on EuRoC. Gaussian optimization runs with CUDA.\\
Stereo-GS~\cite{stereogs} & Stereo DROID-SLAM and FoundationStereo, optimized Gaussians & Reports 23.70~dB mean PSNR across its seven EuRoC scenes and 22.47~dB across its TartanAir test scenes.\\
StereoGS-SLAM~\cite{semantic} & Passive RGB stereo, learned depth and semantic Gaussians & Adapts the size of Gaussian primitives to scene depth and jointly evaluates localization, rendering and semantics.\\
AERGS-SLAM~\cite{aergs} & Stereo, learned illumination robustness and exposure modeling & Evaluates pose RMSE and novel-view appearance under EuRoC exposure perturbations and separate captures.\\
GeoGS-SLAM~\cite{geogs} & Monocular input and geometry-focused Gaussians & Studies surface-oriented optimization and loop correction of the Gaussian map.\\
SurfSLAM~\cite{surfslam} & Stereo with IMU, pressure and DVL for the full system & Underwater depth, global registration and real shipwreck sequences, with a different sensor suite.\\
\bottomrule
\end{tabular}
\end{table}

\clearpage
\section{Matched comparisons on public sequences}
\label{sec:public}

\subsection{Sequences and published baselines}
We add two rendered TartanAir V2 sequences~\cite{tartanv2} and one physical EuRoC flight segment~\cite{euroc}. House comprises all 116 pairs of \texttt{ArchVizTinyHouseDay/easy/P000}. Factory comprises indices 0--199 of \texttt{AbandonedFactory2/hard/P004}. Both sequences appear in the published StereoSplat test split~\cite{stereosplat}. The TartanAir pairs use a 0.25~m baseline, $f=320$~px and a common $640\times480$ center crop from $640\times640$ source images. Every tenth pair starting at index 5 is held out. This leaves 104 and 180 pairs for tracking and reconstruction and 12 and 20 novel-view probes, respectively. In EuRoC we use 320 synchronized pairs, indices 100--419 of \texttt{V1\_01\_easy}, at $752\times480$ after calibrated rectification. The body reference is interpolated in time and transformed to the rectified left-camera frame for scoring. This segment is used to assess localization.

We execute the LIBVISO2 stereo odometry core~\cite{libviso}, the SceneFlow HITNet checkpoint~\cite{hitnet}, the CREStereo ten-iteration checkpoint~\cite{crestereo}, and the public S$^2$M$^2$-S checkpoint~\cite{s2m2} on CPU. Stereo inputs and calibration are shared across methods. LIBVISO2 is scored as odometry. A second experiment passes its poses into our own mapping backend. HITNet and CREStereo use public ONNX exports. S$^2$M$^2$ uses the authors' PyTorch release with three refinements at float32 precision. The released architecture uses a U-Net for the global refinement stage~\cite{s2m2}. Published weights stay frozen, and each model uses the documented image scaling. Fusion with HITNet gates disparity by the left--right disagreement (1.5~px), and fusion with S$^2$M$^2$ uses the authors' published visibility and confidence thresholds. Our SGM uses the contrast normalization and matching checks of the original tracker. The depth range is common to all frontends. Every second held-out pair is used for the single-pair comparison, for 6 House and 10 Factory pairs. All 32 held-out left views score map depth.

The S$^2$M$^2$ paper lists TartanAir among its training sources~\cite{s2m2}. We could not establish whether either TartanAir V2 route, environment, or related assets occur in the training set of the released checkpoint used here. A split for StereoSplat does not establish independence from S$^2$M$^2$ pretraining. The learned-frontend results are conditional comparisons on the selected clips.

\subsection{Temporal SIFT tracking variant}
The two new TartanAir routes exposed early failures in the original tracker. We evaluate a follow-up variant using mutual temporal SIFT matches~\cite{sift} with a 0.80 descriptor ratio. Let $K$ be the intrinsic matrix, $b$ the stereo baseline, $d_i$ disparity at pixel $\tilde{u}_i$, and $\pi$ perspective projection. The relative pose is initialized by PnP with RANSAC using
\begin{equation}
 X_i=\frac{fb}{d_i}K^{-1}\tilde u_i,\qquad e_i(T)=\left\|\pi\bigl(K(RX_i+t)\bigr)-u_j\right\|_2,\qquad T=(R,t).
\end{equation}
Here $T$ maps the earlier camera coordinates to the current camera. We initialize with a 2.1~px reprojection gate and refine by Levenberg--Marquardt. Where the target pixel has depth $z_j$, the added visibility gate is
\begin{equation}
 \left|[TX_i]_z-z_j\right| < 0.03~\mathrm{m}+2.65\sqrt{\sigma_{z,i}^2+\sigma_{z,j}^2}.
\end{equation}
The tolerance uses heuristic axial depth scales. It omits uncertainty in the relative pose and the change in source depth direction under the relative rotation. For $z=fb/d$, the first-order relationship is $\sigma_z\simeq z^2\sigma_d/(fb)$. We check every other stored successful reference in reverse order, with a maximum gap of 20 original frame indices, and use the first passing reference. The gate rejects inconsistent available depths. Missing target depths may still contribute to reprojection refinement. The variant reuses the loop verifier and mapper. It was developed after observing these two routes.

\subsection{Localization protocol and results}
\begin{figure}[htbp]
\centering
\includegraphics[width=\linewidth]{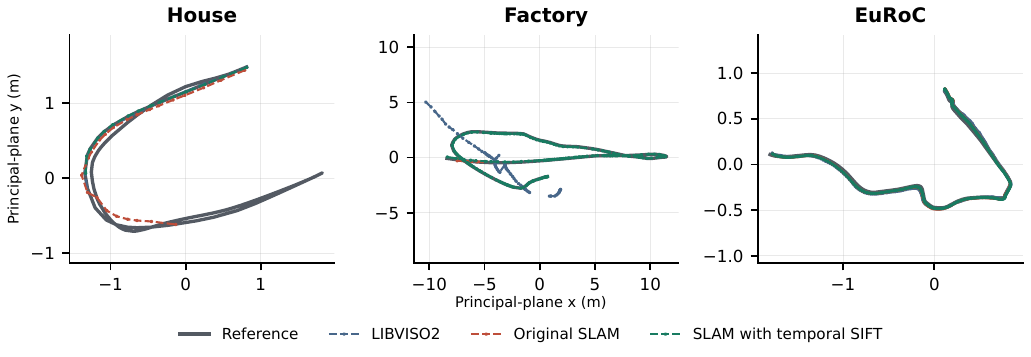}
\caption{Reference and estimated paths projected into each reference trajectory's principal plane. The plots show the available poses after metric rigid alignment. Dashed estimates terminate where tracking stops. The nearly coincident curves on EuRoC are visible as a single narrow bundle.}
\label{fig:public-trajectories}
\end{figure}

We report position ATE after rigid alignment at fixed scale and relative translation RMSE (RPE) at a one-second offset. ATE on individual tracked subsets is listed alongside pose coverage. A paired ATE uses exactly the same reference timestamps when at least two trackers reach 80\% coverage and share at least 15 poses. The 80\% policy is applied to reporting paired scores. It has no role in the tracker. Figure~\ref{fig:public-trajectories} shows the rigid-aligned trajectories.

\begin{table}[htbp]
\centering\small\setlength{\tabcolsep}{6pt}
\caption{Localization from calibrated stereo. One-second RPE and both ATE columns are in centimeters. Asterisks indicate a tracked fraction below 80\%. The EuRoC paired comparison uses all 320 timestamps.}
\label{tab:public-poses}
\begin{tabular}{@{}llrrrr@{}}
\toprule
Scene & Tracker & Tracked & ATE (cm) & Paired ATE & RPE (cm) \\
\midrule
House & LIBVISO2 & 16/104 & 1.08$^{*}$ & -- & -- \\
 & Original SLAM & 23/104 & 7.23$^{*}$ & -- & -- \\
 & SLAM with temporal SIFT & 15/104 & 0.72$^{*}$ & -- & -- \\
\addlinespace[3pt]
Factory & LIBVISO2 & 83/180 & 423.90$^{*}$ & -- & -- \\
 & Original SLAM & 7/180 & 59.14$^{*}$ & -- & -- \\
 & SLAM with temporal SIFT & 180/180 & 5.61 & -- & 3.53 \\
\addlinespace[3pt]
EuRoC & LIBVISO2 & 320/320 & 2.97 & 2.97 & 3.34 \\
 & Original SLAM & 320/320 & 2.05 & 2.05 & 3.15 \\
 & SLAM with temporal SIFT & 320/320 & 2.02 & 2.02 & 3.17 \\
\bottomrule
\end{tabular}

\end{table}

On EuRoC, all three trackers return every pose. The original stereo tracker achieves 2.05~cm ATE compared with 2.97~cm from LIBVISO2 on the same timestamps. The temporal SIFT variant achieves 2.02~cm. On Factory the variant returns all 180 poses with 5.61~cm ATE and 3.53~cm one-second RPE. The first-15-pose alignment gives 10.67~cm ATE for this run. The original tracker and LIBVISO2 return 7 and 83 poses, respectively. On House, the counts are 23, 16 and 15 for the original, LIBVISO2 and temporal SIFT. The short successful subsequences there account for the small subset ATEs. No loop constraint was accepted by either of our trackers on these three routes.

\subsection{Depth completeness and visible surfaces}
The reference mask $\Omega$ contains finite depth in $[0.55,7.8]$~m. Single-pair evaluation further requires $u_L-fB/z\ge1$ in the right image. The mask tests geometric overlap and can include right-view occlusions. The shared score range includes depths below the standard SGBM configuration's nominal near limit of about 0.72~m on TartanAir. This measures performance on a fixed application range. It does not control the competing methods' disparity support. For a predicted depth $\hat z_i$ with validity $v_i$, we compute depth coverage $C$, the fraction of all rays with accurate depth $A_\tau$, and the fraction of premature first hits $P_{10}$,
\begin{align}
 C &= \frac{1}{|\Omega|}\sum_{i\in\Omega} v_i,&
 A_\tau &= \frac{1}{|\Omega|}\sum_{i\in\Omega}v_i\one\{|\hat z_i-z_i|\leq\tau\},\\
 P_{10} &= \frac{1}{|\Omega|}\sum_{i\in\Omega}v_i\one\{\hat z_i<z_i-0.10~\mathrm{m}\}.
\end{align}
Edge $A_5$ uses a one-pixel expansion of the pixels bordering a neighboring depth jump above 12~cm. For $F_5^{3D}$ we unproject every fourth row and column of the reference and predicted depth with $K^{-1}$ and measure bidirectional nearest-neighbor precision $p$ and recall $r$ at 5~cm. We pool the correspondence counts across views and compute $F_5^{3D}=2pr/(p+r)$. This is a visibility-restricted measure in the held-out cameras. The artifact includes the individual view scores and counts of eligible rays.

\begin{table}[htbp]
\centering\small\setlength{\tabcolsep}{7pt}
\caption{Stereo depth from a single pair on the same eligible pixels. Coverage, $A_5$ and $A_{10}$ are percentages. MAE is computed where each method returns depth.}
\label{tab:public-matching}
\begin{tabular}{@{}llrrrr@{}}
\toprule
Scene & Frontend & Coverage & $A_5$ & $A_{10}$ & MAE (cm) \\
\midrule
House & SGM & 52.72 & 38.86 & 43.48 & 11.79 \\
 & HITNet & 98.88 & 66.60 & 72.74 & 26.53 \\
 & CREStereo & 99.27 & 90.00 & 92.53 & 4.75 \\
 & S$^2$M$^2$-S & 99.61 & 90.71 & 93.31 & 11.79 \\
\addlinespace[3pt]
Factory & SGM & 77.00 & 35.60 & 53.51 & 16.51 \\
 & HITNet & 95.03 & 29.80 & 37.53 & 110.67 \\
 & CREStereo & 98.90 & 76.25 & 86.52 & 10.01 \\
 & S$^2$M$^2$-S & 99.39 & 78.53 & 89.64 & 8.06 \\
\addlinespace[3pt]
\bottomrule
\end{tabular}

\end{table}

\begin{figure}[htbp]
\centering
\includegraphics[width=\linewidth]{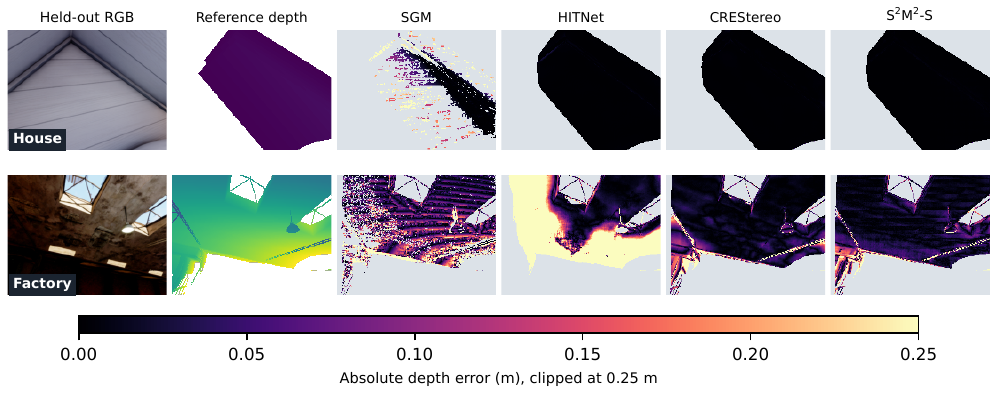}
\caption{Input RGB, reference depth from 0.55 to 7.8~m, and single-pair absolute depth errors for our SGM and the released neural checkpoints. Gray indicates missing prediction or depth outside the evaluation range. The probe for each route is the lower median index of its stereo evaluation pairs.}
\label{fig:public-matching}
\end{figure}

In the controlled fusion experiment the first four entries for each scene in Table~\ref{tab:public-map} share the reference poses. Maps use 3.5~cm voxels and integrate every third available pose plus the last one. The same TSDF crossings are used with and without the free-space verification step when SGM is fixed. The estimated-pose runs build and verify their maps with visual poses. On Factory the temporal SIFT poses support a paired mapping comparison with SGM and S$^2$M$^2$ depth. The estimated map frame is rigidly aligned to the reference using pose anchors from the first 15 localized frames. All maps are rendered from held-out reference cameras for evaluation. Tracking fragments with fewer than 20 poses appear in the trajectory comparison.

\begin{table}[htbp]
\centering\small\setlength{\tabcolsep}{4pt}
\caption{Held-out novel-view metric geometry. Poses counts the frames with available poses before the common fusion stride. Coverage and all surface scores are percentages. The first four rows for each scene use reference poses. Subsequent rows use recovered poses with verified TSDF. $P_{10}$ is the premature hit rate.}
\label{tab:public-map}
\begin{tabular}{@{}llrrrrrr@{}}
\toprule
Scene & Map & Poses & Coverage & $A_5$ & Edge $A_5$ & $F_5^{3D}$ & $P_{10}$ \\
\midrule
House & SGM + uniform TSDF & 104 & 98.55 & 56.27 & 20.62 & 67.81 & 32.65 \\
 & SGM + verified TSDF & 104 & 94.91 & 68.31 & 33.61 & 79.08 & 11.09 \\
 & HITNet + verified TSDF & 104 & 93.57 & 74.15 & 25.78 & 82.77 & 12.17 \\
 & S$^2$M$^2$-S + verified TSDF & 104 & 98.23 & 88.64 & 38.28 & 92.43 & 6.00 \\
\addlinespace[2pt]
 & Original SLAM + SGM & 23 & 83.17 & 41.64 & 22.50 & 56.48 & 14.92 \\
\addlinespace[3pt]
Factory & SGM + uniform TSDF & 180 & 93.35 & 25.54 & 22.29 & 27.03 & 51.86 \\
 & SGM + verified TSDF & 180 & 91.15 & 40.71 & 33.65 & 41.02 & 22.53 \\
 & HITNet + verified TSDF & 180 & 81.86 & 32.16 & 20.68 & 33.88 & 35.22 \\
 & S$^2$M$^2$-S + verified TSDF & 180 & 97.11 & 79.39 & 42.64 & 80.10 & 6.78 \\
\addlinespace[2pt]
 & LIBVISO2 + SGM & 83 & 54.41 & 4.37 & 4.23 & 5.84 & 29.62 \\
 & Temporal SIFT + SGM & 180 & 91.14 & 28.51 & 21.32 & 28.76 & 34.53 \\
 & Temporal SIFT + S$^2$M$^2$-S & 180 & 96.34 & 46.99 & 23.48 & 45.97 & 21.92 \\
\addlinespace[3pt]
\bottomrule
\end{tabular}

\end{table}

\begin{figure}[htbp]
\centering
\includegraphics[width=\linewidth]{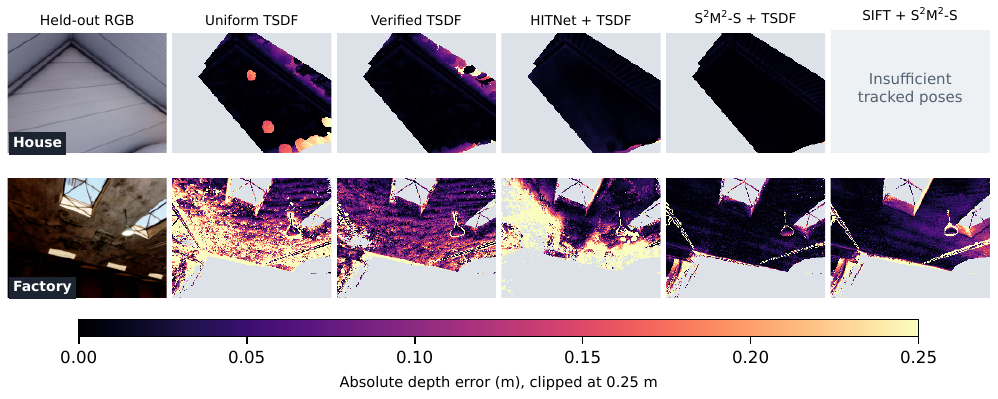}
\caption{Held-out absolute depth errors for uniform and verified TSDF with SGM, verified TSDF with HITNet or S$^2$M$^2$, and the pipeline using estimated temporal SIFT poses and S$^2$M$^2$ depth. The four TSDF columns use reference poses. Gray indicates a missing prediction or an excluded depth.}
\label{fig:public-map}
\end{figure}

\begin{figure}[htbp]
\centering
\includegraphics[width=\linewidth]{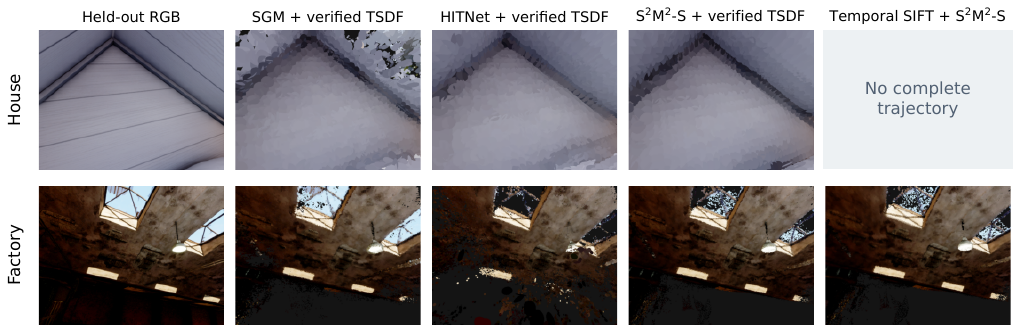}
\caption{Held-out camera frames and color renderings of the corresponding reconstructed surface disks. The first three map columns share the reference poses. Dark regions have no rendered surface. The last column uses the recovered temporal SIFT poses.}
\label{fig:public-views}
\end{figure}

\paragraph{Effect of surface verification.}
With SGM and reference poses fixed, verification raises held-out $A_5$ from 56.27\% to 68.31\% on House and from 25.54\% to 40.71\% on Factory. Coverage changes from 98.55\% to 94.91\% and from 93.35\% to 91.15\%, respectively. Premature first hits fall from 32.65\% to 11.09\% on House and from 51.86\% to 22.53\% on Factory. These changes quantify the cost in coverage and the improvement in surface position from the same stereo observations.

\paragraph{Depth accuracy and the choice of frontend.}
On House, S$^2$M$^2$ has 90.71\% single-pair $A_5$ and 99.61\% coverage, compared with 90.00\% and 99.27\% for CREStereo. CREStereo has a lower valid-pixel MAE, 4.75~cm versus 11.79~cm, reflecting the effect of larger errors on a mean. In the mapping evaluation, verified TSDF with S$^2$M$^2$ and reference poses reaches 88.64\% $A_5$, 98.23\% coverage and 92.43\% $F_5^{3D}$. With the original estimated poses and SGM, $A_5$ is 41.64\% from a partial trajectory. Figure~\ref{fig:public-views} shows the differences at a common view of each route.

The single-pair repeat uses all 16 archived test pairs across both sequences. On House, 347,009 of 1,209,817 eligible rays have reference depth below 0.75~m. Restricting the mask to $[0.75,7.8]$~m gives $A_5$ of 49.75\%, 53.91\%, 86.15\%, and 87.12\% for SGM, HITNet, CREStereo, and S$^2$M$^2$, respectively. The Factory mask contains no rays below 0.75~m. This diagnostic shows sensitivity of the House comparison to the evaluated depth span.

On Factory, single-pair $A_5$ is 78.53\% for S$^2$M$^2$ and 76.25\% for CREStereo. With the 180 estimated temporal SIFT poses held fixed, replacing SGM by S$^2$M$^2$ raises map $A_5$ from 28.51\% to 46.99\%, coverage from 91.14\% to 96.34\%, and $F_5^{3D}$ from 28.76\% to 45.97\%. The premature hit rate drops from 34.53\% to 21.92\%. Edge $A_5$ reaches 23.48\%. With the same S$^2$M$^2$ inputs and reference poses, $A_5$ reaches 79.39\% and edge $A_5$ reaches 42.64\%. The gap isolates the sensitivity of the fused map to pose error for this trajectory. S$^2$M$^2$ takes about three seconds per pair on the test CPU in the single-pair run.

\paragraph{Relationship to StereoSplat.}
StereoSplat~\cite{stereosplat} reports novel-view rendering and depth metrics over its complete TartanAir V2 split. The released table gives AbsRel of 0.058 and $\delta_1$ of 94.95\%, with external MAC-VO poses in the paper protocol. Our two routes belong to that split and use a different frame protocol, metric range and geometric measures. The released StereoSplat renderer requires CUDA. We use its paper and released scores to compare methodology, while Tables~\ref{tab:public-poses}--\ref{tab:public-map} contain locally executed CPU runs.

\clearpage
\section{Comparison with complete stereo SLAM systems}
\label{sec:slam-systems}

\subsection{Matched replay}
We replay the three sequences of Section~\ref{sec:public} through the published ORB-SLAM2 implementation~\cite{orb2} and the CPU release of RTAB-Map 0.24.2~\cite{rtabmap}. Both receive synchronized rectified stereo with the same image grid, calibration, frame indices, and timestamps as our methods. The replay stores the two camera images in the public dataset runner's expected grayscale format. Images from the 32 held-out TartanAir views are withheld from every system. The inputs contain no reference poses, reference depth, IMU or LiDAR measurements.

The ORB-SLAM2 adapter calls the upstream stereo pipeline with its EuRoC feature settings and 1,200 requested ORB features. It exports the final per-frame camera trajectory after local mapping and loop closing. Its viewer is disabled. RTAB-Map uses the stock stereo dataset runner, frame-to-map stereo odometry, and incremental visual SLAM. Detection-rate thinning, minimum-motion updates, and automatic odometry resets are disabled. Rehearsal similarity is set to 1 to retain similar consecutive nodes. Camera poses are exported in the optical frame from the optimized database. The raw odometry export provides a matched graph-optimization diagnostic. We compare the outputs after each system has processed its full input.

\subsection{Localization and loop constraints}
\begin{figure}[htbp]
\centering
\includegraphics[width=\linewidth]{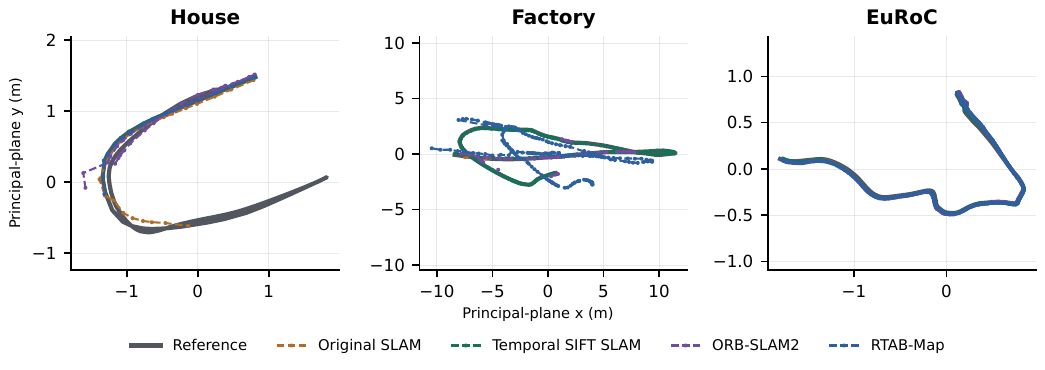}
\caption{Reference trajectories and the final localized frames after rigid alignment. The paths are shown in the principal plane of each reference. Gaps of more than two frame indices break the estimated path.}
\label{fig:systems-trajectories}
\end{figure}

Table~\ref{tab:systems-poses} gives absolute trajectory errors (ATE) in centimeters, with rigid alignment and unit scale. The prefix alignment uses pose anchors from up to the first 15 localized frames. Paired ATE uses the shared timestamps of the systems returning at least 80\% of the inputs, with at least 15 shared poses. A frame counts as localized when the final pose export contains its timestamp. The plot in Figure~\ref{fig:systems-trajectories} shows the extent of each surviving trajectory.

\begin{table}[htbp]
\centering\small\setlength{\tabcolsep}{5pt}
\caption{Stereo-only localization after the full replay. ATE, prefix ATE and one-second RPE are in centimeters. Asterisks mark errors computed on less than 80\% of the route.}
\label{tab:systems-poses}
\begin{tabular}{@{}llrrrrr@{}}
\toprule
Scene & System & Poses & ATE & Prefix ATE & Paired ATE & RPE \\
\midrule
House & Original SLAM & 23/104 & 7.23$^{*}$ & 8.41$^{*}$ & -- & -- \\
 & Temporal SIFT SLAM & 15/104 & 0.72$^{*}$ & 0.78$^{*}$ & -- & -- \\
 & ORB-SLAM2 & 31/104 & 7.88$^{*}$ & 7.90$^{*}$ & -- & -- \\
 & RTAB-Map & 16/104 & 1.64$^{*}$ & 1.68$^{*}$ & -- & -- \\
\addlinespace[3pt]
Factory & Original SLAM & 7/180 & 59.14$^{*}$ & 59.33$^{*}$ & -- & -- \\
 & Temporal SIFT SLAM & 180/180 & 5.61 & 10.67 & 5.60 & 3.53 \\
 & ORB-SLAM2 & 64/180 & 161.78$^{*}$ & 169.65$^{*}$ & -- & -- \\
 & RTAB-Map & 179/180 & 258.79 & 345.49 & 258.79 & 110.89 \\
\addlinespace[3pt]
EuRoC & Original SLAM & 320/320 & 2.05 & 11.23 & 2.05 & 3.15 \\
 & Temporal SIFT SLAM & 320/320 & 2.02 & 11.76 & 2.02 & 3.17 \\
 & ORB-SLAM2 & 320/320 & 2.58 & 12.51 & 2.58 & 3.17 \\
 & RTAB-Map & 320/320 & 2.28 & 12.37 & 2.28 & 3.21 \\
\addlinespace[3pt]
\bottomrule
\end{tabular}

\end{table}

\begin{table}[htbp]
\centering\small\setlength{\tabcolsep}{6pt}
\caption{Effect of RTAB-Map's pose graph on camera position error with timestamps held fixed. Both ATE columns are in centimeters.}
\label{tab:systems-graph}
\begin{tabular}{@{}lrrr@{}}
\toprule
Scene & Shared poses & Odometry ATE & Graph ATE \\
\midrule
House & 16 & 1.64 & 1.64 \\
Factory & 179 & 267.72 & 258.79 \\
EuRoC & 320 & 2.47 & 2.28 \\
\bottomrule
\end{tabular}

\end{table}

\subsection{Surface accuracy at a fixed depth frontend}
To quantify the geometry each camera trajectory supports, all systems use the same S$^2$M$^2$-S depth estimates and verified 3.5~cm TSDF backend for this comparison. Fusion candidates are fixed on the input timeline at every third pair plus the last pair. Each map integrates the available poses at those indices. We align maps using only the first 15 available poses for each system and render the 32 held-out reference cameras. $A_5$ counts accurate depths within 5~cm over all eligible rays. The same depth range and surface metrics of Section~\ref{sec:public} apply. A trajectory with fewer than 20 poses is reported in the pose comparison and does not produce a scored map. This experiment compares the impact of the SLAM poses on a shared metric reconstruction. The source SLAM systems also maintain their native maps during replay.

\begin{table}[htbp]
\centering\small\setlength{\tabcolsep}{4pt}
\caption{Geometry on identical held-out views with the same stereo depth and fusion. Fused counts poses actually integrated. Coverage and surface metrics are percentages. A dash indicates an unscored map.}
\label{tab:systems-maps}
\begin{tabular}{@{}llrrrrrr@{}}
\toprule
Scene & Pose source & Fused & Coverage & $A_5$ & Edge $A_5$ & $F_5^{3D}$ & $P_{10}$ \\
\midrule
House & Original SLAM & 8 & 90.06 & 54.28 & 26.92 & 67.26 & 12.36 \\
 & Temporal SIFT SLAM & -- & -- & -- & -- & -- & -- \\
 & ORB-SLAM2 & 12 & 78.52 & 18.99 & 15.34 & 30.62 & 31.57 \\
 & RTAB-Map & -- & -- & -- & -- & -- & -- \\
\addlinespace[3pt]
Factory & Original SLAM & -- & -- & -- & -- & -- & -- \\
 & Temporal SIFT SLAM & 61 & 96.34 & 46.99 & 23.48 & 45.97 & 21.92 \\
 & ORB-SLAM2 & 23 & 71.63 & 17.36 & 10.60 & 19.87 & 28.11 \\
 & RTAB-Map & 61 & 87.93 & 14.41 & 7.60 & 14.70 & 46.10 \\
\addlinespace[3pt]
\bottomrule
\end{tabular}

\end{table}

\begin{figure}[htbp]
\centering
\includegraphics[width=\linewidth]{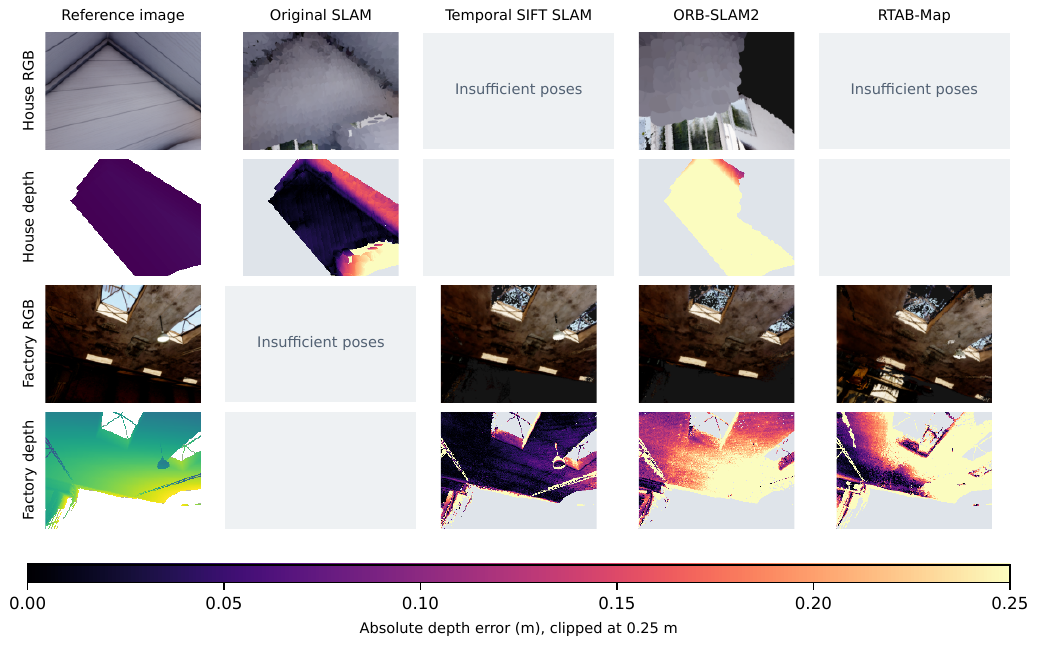}
\caption{Held-out RGB, surface-disk renderings and absolute depth errors with the common reconstruction backend. The first column shows the RGB reference and metric depth. The remaining depth panels use the error scale. Gray denotes a missing hit or a ray outside the scoring range.}
\label{fig:systems-maps}
\end{figure}

\paragraph{House and EuRoC.}
ORB-SLAM2 has the most localized House frames (31 of 104), followed by the original tracker (23), RTAB-Map (16), and the temporal SIFT variant (15). Its exported trajectory includes both the start and the final input frame. The two scored partial maps give 18.99\% $A_5$ from ORB-SLAM2 poses and 54.28\% from the original tracker. Their maps cover 78.52\% and 90.06\% of eligible depth rays. Every tracker loses substantial portions of House, so these map results describe partial reconstructions. On EuRoC all four trackers localize all 320 frames. The paired ATE is 2.02~cm with temporal SIFT, 2.05~cm with our original tracker, 2.28~cm with RTAB-Map and 2.58~cm with ORB-SLAM2. The one-second RPE spans 3.15--3.21~cm. This run compares localization on one real sequence segment.

\paragraph{Pose-graph diagnostic.}
For RTAB-Map on Factory, pose-graph optimization lowers ATE from 2.68~m to 2.59~m over 179 shared timestamps. The database contains 33 global loop edges and one spatial-proximity edge. On EuRoC, the optimized graph lowers ATE from 2.47~cm to 2.28~cm across all 320 timestamps. On House, RTAB-Map exports a short trajectory with zero loop edges. These are per-clip measurements from the configuration in Section~\ref{sec:slam-systems}.

\paragraph{Factory.}
On the 179 timestamps shared by the two trackers with at least 80\% pose coverage, the temporal SIFT variant reaches 5.60~cm ATE and RTAB-Map reaches 2.59~m. ORB-SLAM2 localizes 64 of 180 input frames with 1.62~m ATE over that subset. With identical S$^2$M$^2$ depth and surface verification, $A_5$ is 46.99\% for the temporal SIFT poses, 17.36\% for ORB-SLAM2 and 14.41\% for RTAB-Map. Coverage is 96.34\%, 71.63\% and 87.93\%, respectively. Both the temporal SIFT and RTAB-Map maps fuse all 61 candidate frames. Their different surface scores reflect the influence of poses even when their dense depth inputs match exactly. The temporal SIFT map still reaches 23.48\% $A_5$ at depth edges, with a premature hit rate of 21.92\% over all eligible rays. These residual errors limit its use for precise obstacle geometry on this route.

\paragraph{Repeat executions.}
Another execution of the configured Factory RTAB-Map run exported 180 poses and yielded 53.21~cm subset ATE. Its map uses the same 61 dense stereo frames, and $A_5$ drops to 8.46\%. The repeat ORB-SLAM2 run exports 53 Factory poses at 96.55~cm subset ATE, and the map from its 18 integrated poses gives 8.47\% $A_5$. On House the ORB-SLAM2 pose count changes from 31 to 22. The main tables identify the archived single runs. The run sensitivity limits quantitative rankings, and whole-trajectory translation ATE does not determine first-surface accuracy.

\clearpage
\section{Independent physical geometry and refinement ablation}
\label{sec:leica-validation}

\subsection{Real geometry protocol}
The EuRoC archives include Leica Nova MS50 reference scans. We use two flight segments with different Vicon room configurations, V1\_01\_easy stereo indices 100--419 and V2\_02\_medium indices 420--739~\cite{euroc}. Each segment reserves positions $5,15,\dots,315$ within the clip. Both cameras at those positions are excluded from tracking and fusion. The remaining 288 images per camera are replayed at their published timestamps. The Vicon reference and Leica scan are loaded for scoring, and reference poses are also used in the explicitly controlled fusion rows. MASt3R-SLAM evaluates reconstruction against the EuRoC scans~\cite{mast3r}. CodeVIO uses scan-projected depths~\cite{codevio}. We measure ray-space metric depth of a map rendered from withheld camera views.

We apply the scanner's published $T_{WR}$ and project each scan into the rectified held-out camera using ground-truth poses. The nearest scan point defines a pixel's depth. We only score finite depths within $[0.55,7.8]$~m where at least six pixels in the $3\times3$ neighborhood have scan support and the supported depths vary by less than $0.04+0.015z_{\min}$~m. These restrictions reduce cross-surface bleed and remove sparse regions. Table~\ref{tab:validation-real} describes results on the retained \LaserRayCount{} rays. The mask reduces coverage of discontinuities. The synthetic tests remain the direct edge-accuracy assessment. The alignment uses the first 15 available poses and their axes at unit scale. No alignment is optimized against a scan surface or test depth.

\subsection{Bounded local correction}
With the surface set frozen after verification, an optional step adjusts its placement. A crossing with center $q$ and unit normal $n$ projects to image position $u_i$ with optical-axis depth $z_i(q)$. We bilinearly interpolate valid samples of $D_i$ at $u_i$ in a smooth neighborhood. The stereo observation is $p_i=q+e_i r_i$, for $e_i=D_i(u_i)-z_i(q)$ and $r_i=R_iK^{-1}\tilde u_i$. The axial uncertainty $\sigma_i$ propagates to uncertainty in the normal direction via $a_i=n^\top r_i$. The crossing displacement $\delta$ solves a one-dimensional regularized fit,
\begin{align}
 \underset{|\delta|\leq0.55v}{\operatorname{minimize}}\quad
 &\frac{\delta^2}{v^2}+\sum_i w_i(\delta-a_i e_i)^2,\\
 w_i&=\frac{(1-(e_i/m_i)^2)^2}{(0.012)^2+a_i^2\sigma_i^2},\qquad
 \delta^*=\operatorname{clip}\left(\frac{\sum_i w_i a_i e_i}{v^{-2}+\sum_i w_i},-0.55v,0.55v\right).
\end{align}
The voxel spacing is $v=0.035$~m and $m_i$ is the hit radius from the visibility test, evaluated using the noise scale at the upper-left interpolation pixel. The four bilinear samples must pass confidence, and the $3\times3$ spread at that pixel must be below $0.018+0.020z_i(q)$~m. Observations need $|e_i|<m_i$ and $|a_i|>0.3$, and a crossing needs at least two usable depth observations. The constant-weight variant uses $w_i=0.025^{-2}$. The normal update estimates unit directions from centered inverse-depth gradients, signs them to agree with $n$, and weights each by $(n^\top n_i)^2w_i$ when $|n^\top n_i|\geq 0.65$. It normalizes the sum of these directions and $v^{-2}n$. It can use one usable normal if the crossing has at least two depth observations. All variants keep the crossing set, radii, and poses. The paired 95\% intervals in Table~\ref{tab:validation-abl} use 2,500 moving-block resamples of four consecutive queries and describe within-clip sensitivity.

\begin{table}[htbp]
\centering\small\setlength{\tabcolsep}{4pt}
\caption{EuRoC geometry with Leica depth. Coverage and scores are percentages. Except for the native RTAB-Map cloud, all methods use shared SGM depth and fusion. Reference designates known poses. Native uses all available RTAB-Map poses and its own disparity and cloud integration, with the common disk renderer.}
\label{tab:validation-real}
\begin{tabular}{@{}llrrrrrrr@{}}
\toprule
Clip & Configuration & Fused & $C$ & $A_2$ & $A_5$ & $A_{10}$ & $F_5^{3D}$ & $P_{10}$ \\
\midrule
V1 & SIFT + uniform & 97 & 99.15 & 5.67 & 13.80 & 23.35 & 16.56 & 41.59 \\
 & SIFT + verify & 97 & 98.40 & 5.61 & 13.75 & 23.10 & 14.56 & 28.01 \\
 & SIFT + plain shift & 97 & 98.36 & 5.53 & 13.68 & 22.96 & 14.52 & 28.15 \\
 & SIFT + robust shift & 97 & 98.38 & 5.61 & 13.71 & 23.07 & 14.53 & 28.04 \\
 & SIFT + shift and normal & 97 & 98.50 & 5.62 & 13.72 & 23.04 & 14.44 & 28.04 \\
 & RTAB-Map + verify & 97 & 98.28 & 6.06 & 13.49 & 23.87 & 13.90 & 24.86 \\
 & ORB-SLAM2 + verify & 97 & 98.31 & 6.22 & 13.86 & 24.99 & 14.67 & 25.52 \\
 & Reference + uniform & 97 & 99.84 & 6.53 & 16.53 & 33.61 & 26.19 & 57.96 \\
 & Reference + verify & 97 & 97.56 & 6.41 & 16.10 & 31.68 & 23.17 & 36.50 \\
 & Reference + plain shift & 97 & 97.65 & 6.47 & 16.22 & 31.57 & 23.07 & 36.69 \\
 & Reference + robust shift & 97 & 97.58 & 6.34 & 16.19 & 31.59 & 23.15 & 36.60 \\
 & Reference + shift and normal & 97 & 97.63 & 6.36 & 16.33 & 31.72 & 23.25 & 36.64 \\
 & RTAB-Map native & 288 & 91.87 & 5.41 & 13.63 & 27.43 & 22.37 & 41.91 \\
\addlinespace[2pt]
V2 & SIFT + uniform & 97 & 99.42 & 0.46 & 1.16 & 2.29 & 1.86 & 96.25 \\
 & SIFT + verify & 97 & 95.67 & 6.93 & 16.66 & 30.65 & 22.04 & 39.73 \\
 & SIFT + plain shift & 97 & 95.69 & 6.67 & 16.21 & 30.18 & 21.68 & 40.44 \\
 & SIFT + robust shift & 97 & 95.67 & 6.98 & 16.66 & 30.56 & 22.01 & 39.88 \\
 & SIFT + shift and normal & 97 & 95.67 & 6.98 & 16.65 & 30.58 & 22.03 & 39.83 \\
 & RTAB-Map + verify & 97 & 94.64 & 6.43 & 16.20 & 33.57 & 23.30 & 39.06 \\
 & ORB-SLAM2 + verify & 97 & 95.38 & 5.74 & 15.22 & 28.11 & 21.15 & 54.44 \\
 & Reference + uniform & 97 & 99.65 & 0.53 & 1.26 & 1.95 & 1.70 & 97.18 \\
 & Reference + verify & 97 & 95.88 & 11.93 & 26.42 & 40.71 & 33.84 & 36.12 \\
 & Reference + plain shift & 97 & 95.87 & 10.87 & 25.06 & 40.34 & 32.57 & 36.79 \\
 & Reference + robust shift & 97 & 95.87 & 11.84 & 26.28 & 40.68 & 33.69 & 36.20 \\
 & Reference + shift and normal & 97 & 95.87 & 11.79 & 26.24 & 40.69 & 33.71 & 36.16 \\
 & RTAB-Map native & 288 & 82.65 & 0.58 & 1.50 & 2.99 & 2.72 & 77.45 \\
\addlinespace[2pt]
\bottomrule
\end{tabular}

\end{table}

\begin{table}[htbp]
\centering\small
\caption{Stereo tracking on the physical geometry splits. Trajectory errors use rigid alignment ($\mathrm{SE}(3)$) with unit scale. Prefix ATE uses the alignment applied during surface and depth scoring.}
\label{tab:validation-poses}
\begin{tabular}{@{}llrrr@{}}
\toprule
Clip & Pose source & Tracked & ATE (cm) & Prefix ATE (cm) \\
\midrule
V1 & Temporal SIFT & 288/288 & 2.03 & 11.57 \\
 & RTAB-Map & 288/288 & 2.30 & 12.90 \\
 & ORB-SLAM2 & 288/288 & 2.43 & 11.96 \\
\addlinespace[2pt]
V2 & Temporal SIFT & 288/288 & 5.13 & 8.75 \\
 & RTAB-Map & 288/288 & 6.42 & 10.68 \\
 & ORB-SLAM2 & 288/288 & 18.88 & 36.46 \\
\addlinespace[2pt]
\bottomrule
\end{tabular}

\end{table}

\begin{table}[htbp]
\centering\small\setlength{\tabcolsep}{4pt}
\caption{Refinement ablation, $A_5$ in percent. The last column is a paired moving-block 95\% interval for the change from verified crossings to shift and normal refinement, in percentage points. Pose and stereo inputs are fixed within each row.}
\label{tab:validation-abl}
\begin{tabular}{@{}llrrrrr@{}}
\toprule
Scene & Poses & Verified & Plain shift & Robust shift & + normals & $95\%$ CI \\
\midrule
V1 & Wide & 13.75 & 13.68 & 13.71 & 13.72 & [-0.08, 0.02] \\
V1 & Reference & 16.10 & 16.22 & 16.19 & 16.33 & [0.00, 0.37] \\
V2 & Wide & 16.66 & 16.21 & 16.66 & 16.65 & [-0.02, 0.02] \\
V2 & Reference & 26.42 & 25.06 & 26.28 & 26.24 & [-0.32, -0.05] \\
House & Reference & 88.64 & 88.47 & 88.63 & 88.67 & [-0.04, 0.04] \\
Factory & Reference & 79.39 & 79.70 & 79.62 & 79.75 & [0.25, 0.44] \\
Factory & Wide & 46.99 & 47.19 & 47.04 & 47.15 & [-0.04, 0.27] \\
\bottomrule
\end{tabular}

\end{table}

\begin{table}[htbp]
\centering\small
\caption{Stereo frontend comparison at equal fusion cadence, fixed SIFT poses and shared verified TSDF. Metrics are percentages. The learned model is an unmodified released checkpoint. Its EuRoC frames are padded to a multiple of 32 before inference and cropped back.}
\label{tab:validation-frontends}
\begin{tabular}{@{}llrrrrr@{}}
\toprule
Clip & Stereo & Fused & $C$ & $A_5$ & $F_5^{3D}$ & $P_{10}$ \\
\midrule
V1 & SGM & 33 & 97.69 & 13.36 & 14.58 & 28.59 \\
 & S$^2$M$^2$-S & 33 & 98.93 & 12.34 & 12.30 & 24.93 \\
V2 & SGM & 33 & 90.52 & 14.94 & 21.31 & 41.76 \\
 & S$^2$M$^2$-S & 33 & 97.93 & 19.29 & 23.70 & 37.51 \\
\bottomrule
\end{tabular}

\end{table}

\begin{figure}[htbp]
\centering
\includegraphics[width=\linewidth]{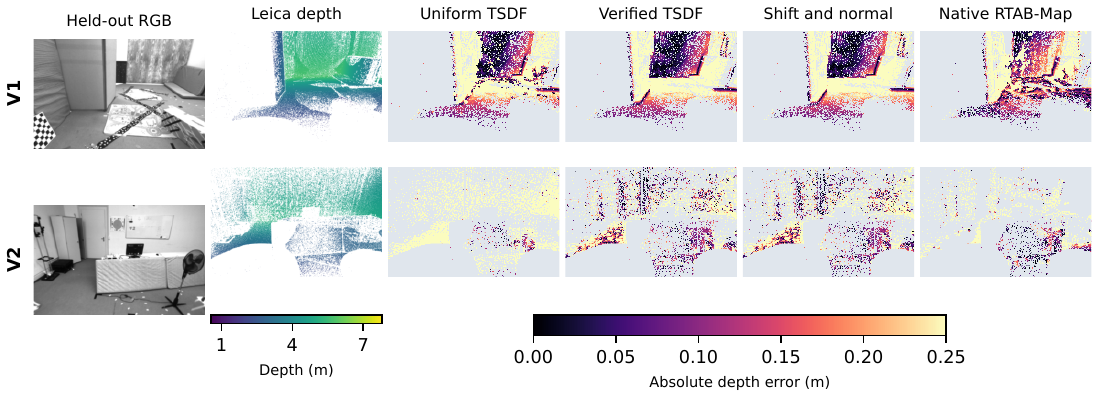}
\caption{RGB background, scan-projected axial depth, and absolute depth errors on the same withheld V1 and V2 views. Gray identifies unscored pixels or missing estimates. Scan depth and absolute error use different scales.}
\label{fig:leica-validation}
\end{figure}

\begin{figure}[htbp]
\centering
\includegraphics[width=\linewidth]{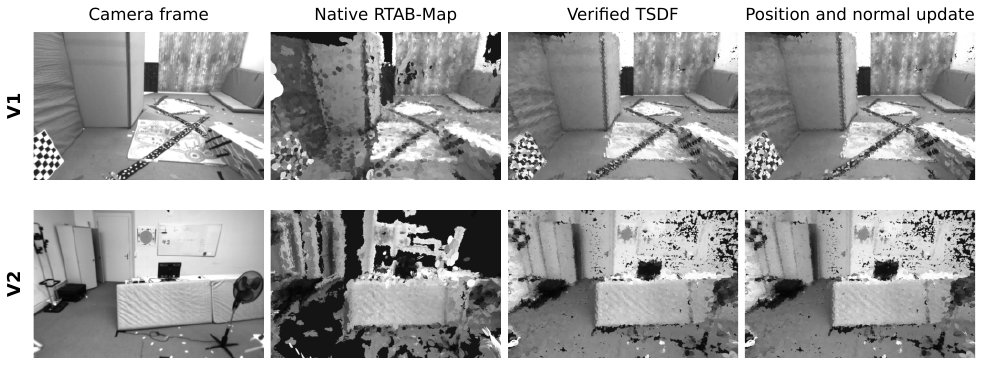}
\caption{Real camera frames beside the native RTAB-Map and stereo TSDF reconstructions on the same withheld views. Colors come from the stereo observations. Dark background marks rays without a rendered disk.}
\label{fig:leica-rgb}
\end{figure}

\begin{figure}[htbp]
\centering
\includegraphics[width=.68\linewidth]{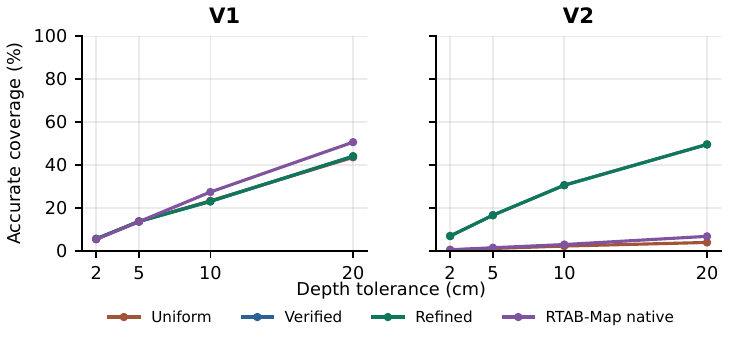}
\caption{Accurate coverage over depth tolerances of 2, 5, 10, and 20~cm.}
\label{fig:leica-curves}
\end{figure}

\paragraph{Where the geometric errors remain.}
With the archived renderer, the V1 visibility test lowers premature hits from 41.59\% to 28.01\% and changes $A_5$ by $-0.05$ percentage points. On V2 it raises $A_5$ from 1.16\% to 16.66\% and lowers premature hits from 96.25\% to 39.73\%. The native RTAB-Map cloud reaches 13.63\% $A_5$ on V1 and 1.50\% on V2. On V1 it also attains 22.37\% $F_5^{3D}$, compared with 14.56\% for our verified surface. At the same SGM depth and mapper, the three pose sources give $A_5$ from 13.49\% to 13.86\% on V1 and from 15.22\% to 16.66\% on V2. Giving the mapper V2 reference poses raises $A_5$ to 26.42\%. The remaining errors persist even with the reference trajectory supplied for fusion.

The tables show the archived pose runs. On a repeat, substituting the new ORB-SLAM2 poses in the common V2 mapper gives 17.23\% $A_5$, compared with 15.22\% in the archived execution and 16.66\% for the temporal SIFT map. The repeat changes their order.

\paragraph{Refinement at fixed crossings.}
With reference poses, the joint shift and normal update raises $A_2$ from 79.72\% to 81.63\% in House and from 57.29\% to 59.01\% in Factory. At Factory's recovered poses, $A_5$ changes from 46.99\% to 47.15\%. The within-clip paired interval is $[-0.05,0.27]$ percentage points. Both real-clip intervals with recovered poses include zero. The correction is bounded by 1.93\,cm and addresses local discretization at the accepted surface. Larger errors in observation or pose can persist after that update.

\paragraph{Dense stereo at a fixed cadence.}
With 33 selected input pairs and identical recovered poses, changing SGM to S$^2$M$^2$-S changes $A_5$ from \VOneSGM{} to \VOneLearned{} on V1 and from \VTwoSGM{} to \VTwoLearned{} on V2. The paired intervals are $[-1.98,-0.16]$ and $[1.07,7.68]$ percentage points. The learned frontend increases coverage in both clips. The direction of its effect on 5\,cm accuracy depends on the clip. This comparison holds the mapper fixed at a lower input cadence than the primary runs.

\paragraph{Stereo accuracy on the query views.}
As a diagnostic, we score fresh SGM depth from the 32 reserved stereo pairs
per clip against the same Leica masks. This uses the query images only for
the diagnostic. The final maps still withhold them. Single-pair $A_5$ is
16.22\% on V1 and 11.21\% on V2, compared with 13.75\% and 16.66\% for the
temporal SIFT verified maps. On the 1.5--3.0~m V1 rays, single-pair $A_5$ is
28.33\% and map $A_5$ is 6.07\%. This comparison exposes low stereo accuracy
and additional losses in some mapped depth ranges. The diagnostic and the map
receive different observations.

\paragraph{CPU cost.}
On the Intel Core i9-13900H, the original temporal SIFT replays with SGM preprocessing took 238.0 and 190.7~s for the 288 input pairs of V1 and V2. The verified map builds took 35.2 and 51.3~s after stereo measurements, with 7.8 and 9.7~s for the optional position and normal update in their evaluation run. These are observed batch wall times with other CPU work present. They exclude depth scoring and do not characterize real-time latency.


\begin{thebibliography}{99}
\bibitem{orb} C. Campos, R. Elvira, J. J. G\'omez Rodr\'iguez, J. M. M. Montiel, and J. D. Tard\'os. ORB-SLAM3: An Accurate Open-Source Library for Visual, Visual--Inertial and Multi-Map SLAM. \emph{IEEE Transactions on Robotics}, 2021. \href{https://arxiv.org/abs/2007.11898}{arXiv:2007.11898}.
\bibitem{curless} B. Curless and M. Levoy. A Volumetric Method for Building Complex Models from Range Images. \emph{SIGGRAPH}, 1996. \href{https://aperture.stanford.edu/papers/volrange/}{Project and paper}.
\bibitem{merrell} P. Merrell, A. Akbarzadeh, L. Wang, P. Mordohai, J.-M. Frahm, R. Yang, D. Nist\'er, and M. Pollefeys. Real-Time Visibility-Based Fusion of Depth Maps. \emph{ICCV}, pp.~1--8, 2007. \href{https://cvg-pub.inf.ethz.ch/WebBIB/papers/2007/MerrellICCV07.pdf}{Paper}. \href{https://doi.org/10.1109/ICCV.2007.4408984}{DOI}.
\bibitem{pixelmvs} J. L. Sch\"onberger, E. Zheng, M. Pollefeys, and J.-M. Frahm. Pixelwise View Selection for Unstructured Multi-View Stereo. \emph{ECCV}, 2016. \href{https://link.springer.com/chapter/10.1007/978-3-319-46487-9_31}{Proceedings}.
\bibitem{gs} B. Kerbl, G. Kopanas, T. Leimk\"uhler, and G. Drettakis. 3D Gaussian Splatting for Real-Time Radiance Field Rendering. \emph{ACM TOG}, 2023. \href{https://repo-sam.inria.fr/fungraph/3d-gaussian-splatting/}{Project and paper}.
\bibitem{twodgs} B. Huang, Z. Yu, A. Chen, A. Geiger, and S. Gao. 2D Gaussian Splatting for Geometrically Accurate Radiance Fields. \emph{SIGGRAPH}, 2024. \href{https://arxiv.org/abs/2403.17888}{arXiv:2403.17888}.
\bibitem{photo} H. Huang, L. Li, H. Cheng, and S.-K. Yeung. Photo-SLAM: Real-Time Simultaneous Localization and Photorealistic Mapping for Monocular, Stereo, and RGB-D Cameras. \emph{CVPR}, 2024. \href{https://arxiv.org/abs/2311.16728}{arXiv:2311.16728}.
\bibitem{stereogs} J. Park, B. Lee, S. Lee, and S. Song. Stereo-GS: Online 3D Gaussian Splatting Mapping Using Stereo Depth Estimation. \emph{Electronics}, 14(22), 4436, 2025. \href{https://www.mdpi.com/2079-9292/14/22/4436}{Publisher}.
\bibitem{semantic} C. Fu and J. Lu. Stereo Gaussian Splatting with Adaptive Scene Depth Estimation for Semantic Mapping. \emph{Journal of Imaging}, 12(3), 105, 2026. \href{https://www.mdpi.com/2313-433X/12/3/105}{Publisher}.
\bibitem{aergs} Z. Zhou, F. Hui, and Y. Liu. AERGS-SLAM: Auto-Exposure-Robust Stereo 3D Gaussian Splatting SLAM. \emph{CVPR}, pp.~40929--40938, 2026. \href{https://openaccess.thecvf.com/content/CVPR2026?day=2026-06-07}{Proceedings}.
\bibitem{geogs} L. Zhou, Y. Kang, J. Pang, S. Sun, T. Bao, and K. Wang. GeoGS-SLAM: Geometry-Only Gaussian Splatting for Dense Monocular SLAM. Preprint, 2026. \href{https://arxiv.org/abs/2607.07452}{arXiv:2607.07452}.
\bibitem{surfslam} O. Bagoren, S. Isaacson, S. Sundar, Y.-C. Sun, A. Sheppard, H. Ma, A. Shariff, R. Vasudevan, and K. A. Skinner. SurfSLAM: Sim-to-Real Underwater Stereo Reconstruction For Real-Time SLAM. 2026. \href{https://arxiv.org/abs/2601.10814v3}{arXiv:2601.10814v3}.
\bibitem{wildflow} S. Nozdrenkov et al. Coral Reefs 3D Photogrammetry (Sweet Corals). Wildflow, 2025. \href{https://huggingface.co/datasets/wildflow/sweet-corals}{Dataset}. \href{https://doi.org/10.57967/hf/5162}{DOI}. CC BY 4.0.
\bibitem{afrl} B. Joshi et al. AFRL Stereo Visual Inertial Underwater Dataset, Bus Outside sequence. \href{https://huggingface.co/datasets/afrl-uw/stereo-vi-underwater-dataset}{Dataset and calibration}. \href{https://huggingface.co/datasets/afrl-uw/stereo-vi-underwater-dataset/blob/main/colmap_groundtruth/bus_outside.txt}{COLMAP reference}.
\bibitem{sgm} H. Hirschm\"uller. Stereo Processing by Semiglobal Matching and Mutual Information. \emph{IEEE TPAMI}, 30(2), 328--341, 2008. \href{https://elib.dlr.de/55367/}{DLR record}. \href{https://doi.org/10.1109/TPAMI.2007.1166}{DOI}.
\bibitem{libviso} A. Geiger, J. Ziegler, and C. Stiller. StereoScan: Dense 3D Reconstruction in Real-time. \emph{IEEE Intelligent Vehicles Symposium}, 2011. \href{https://www.cvlibs.net/software/libviso/}{LIBVISO2 project page}.
\bibitem{hitnet} V. Tankovich, C. H\"ane, Y. Zhang, A. Kowdle, S. Fanello, and S. Bouaziz. HITNet: Hierarchical Iterative Tile Refinement Network for Real-time Stereo Matching. \emph{CVPR}, 2021. \href{https://arxiv.org/abs/2007.12140}{Paper}. \href{https://github.com/nburrus/stereodemo/releases/tag/v0.1-hitnet}{SceneFlow ONNX export}.
\bibitem{crestereo} J. Li, P. Wang, P. Xiong, T. Cai, Z. Yan, L. Yang, J. Liu, H. Fan, and S. Liu. Practical Stereo Matching via Cascaded Recurrent Network with Adaptive Correlation. \emph{CVPR}, 2022. \href{https://arxiv.org/abs/2203.11483}{Paper}.
\bibitem{tartanv2} AirLab, Carnegie Mellon University. TartanAir V2 dataset and data modalities. \href{https://tartanair.org/modalities.html}{Camera and ground-truth conventions}. \href{https://huggingface.co/datasets/theairlabcmu/tartanair2}{Dataset release}. CC BY 4.0.
\bibitem{euroc} M. Burri et al. The EuRoC Micro Aerial Vehicle Datasets. \emph{International Journal of Robotics Research}, 2016. \href{https://projects.asl.ethz.ch/datasets/euroc-mav/}{Dataset}.
\bibitem{eth3d} T. Sch\"ops, J. L. Sch\"onberger, S. Galliani, T. Sattler, K. Schindler, M. Pollefeys, and A. Geiger. A Multi-View Stereo Benchmark with High-Resolution Images and Multi-Camera Videos. \emph{CVPR}, 2017. \href{https://openaccess.thecvf.com/content_cvpr_2017/html/Schops_A_Multi-View_Stereo_CVPR_2017_paper.html}{Proceedings}. \href{https://eth3d.ethz.ch/datasets}{Dataset}.
\bibitem{stereosplat} V. Yugay, D. Rozumny, T. Gevers, E. Vansteenkiste, M. R. Oswald, and D. C. Luvizon. StereoSplat: Metric-Scale Novel View Synthesis via Stereo-Grounded Gaussian Splatting. Preprint, 2026. \href{https://arxiv.org/abs/2610.35902}{arXiv:2610.35902}. \href{https://github.com/facebookresearch/stereo-splat/blob/main/data/splits/tartanv2/test.txt}{TartanAir V2 test split}.
\bibitem{sift} D. G. Lowe. Distinctive Image Features from Scale-Invariant Keypoints. \emph{International Journal of Computer Vision}, 60, 91--110, 2004. \href{https://link.springer.com/article/10.1023/B:VISI.0000029664.99615.94}{Publisher}.
\bibitem{s2m2} J. Min, Y. Jeon, J. Kim, and M. Choi. S$^2$M$^2$: Scalable Stereo Matching Model for Reliable Depth Estimation. \emph{ICCV}, 2025. \href{https://arxiv.org/abs/2507.13229}{Paper}. \href{https://github.com/SamsungLabs/s2m2/tree/cf0fdb3cdb75e3a5373cada0d10129ba247191fc}{Code and release weights}.
\bibitem{orb2} R. Mur-Artal and J. D. Tard\'os. ORB-SLAM2: An Open-Source SLAM System for Monocular, Stereo, and RGB-D Cameras. \emph{IEEE Transactions on Robotics}, 2017. \href{https://arxiv.org/abs/1610.06475}{Paper}. \href{https://github.com/raulmur/ORB_SLAM2/tree/f2e6f51cdc8d067655d90a78c06261378e07e8f3}{Source revision}.
\bibitem{rtabmap} M. Labb\'e and F. Michaud. RTAB-Map as an Open-Source Lidar and Visual Simultaneous Localization and Mapping Library for Large-Scale and Long-Term Online Operation. \emph{Journal of Field Robotics}, 36(2), 416--446, 2019. \href{https://doi.org/10.1002/rob.21831}{Publisher}. \href{https://arxiv.org/abs/2403.06341}{Author copy}. \href{https://github.com/introlab/rtabmap/releases/tag/0.24.2}{Release 0.24.2}.
\bibitem{mast3r} R. Murai, E. Dexheimer, and A. J. Davison. MASt3R-SLAM: Real-Time Dense SLAM with 3D Reconstruction Priors. \emph{CVPR}, 2025. \href{https://arxiv.org/abs/2412.12392}{arXiv:2412.12392}.
\bibitem{codevio} X. Zuo, N. Merrill, W. Li, Y. Liu, M. Pollefeys, and G. Huang. CodeVIO: Visual-Inertial Odometry with Learned Optimizable Dense Depth. \emph{ICRA}, 2021. \href{https://arxiv.org/abs/2012.10133}{arXiv:2012.10133}.
\end{thebibliography}
\end{document}